\documentclass[letterpaper]{article}
\usepackage[preprint]{aaai2027}
\usepackage[hyphens]{url}
\usepackage{graphicx}
\usepackage{natbib}
\usepackage{caption}
\usepackage{amsmath}
\usepackage{amssymb}
\usepackage{booktabs}
\usepackage{array}

\newcommand{\tablebodyfont}{\small}

\graphicspath{{figures/}}

\title{Under Pressure:
Characterizing the Reliability of Learned Rewards in \\ Real-World Robot Reinforcement Learning}
\author{
Zhaolong Shen\textsuperscript{\rm 1,\rm 2,\rm 3}, Chenyu Su\textsuperscript{\rm 4}, Shijie Lian\textsuperscript{\rm 2,\rm 3,\rm 5}, Bin Yu\textsuperscript{\rm 2,\rm 3,\rm 6}, Xiaopeng Lin\textsuperscript{\rm 3,\rm 7}, Haipeng Cao\textsuperscript{\rm 1,\rm 2,\rm 3},\\
Weiwei Shang\textsuperscript{\rm 4}, Zhirui Zhang\textsuperscript{\rm 3}, Cong Huang\textsuperscript{\rm 2,\rm 8}, Kai Chen\textsuperscript{\rm 2,\rm 3,\rm 8}\corresponding, Quan Quan\textsuperscript{\rm 1,\rm 2}
}
\affiliations{
\textsuperscript{\rm 1}Beihang University\\
\textsuperscript{\rm 2}Beijing Zhongguancun Academy\\
\textsuperscript{\rm 3}DeepCybo\\
\textsuperscript{\rm 4}University of Science and Technology of China\\
\textsuperscript{\rm 5}Huazhong University of Science and Technology\\
\textsuperscript{\rm 6}Harbin Institute of Technology\\
\textsuperscript{\rm 7}The Hong Kong University of Science and Technology (Guangzhou)\\
\textsuperscript{\rm 8}Zhongguancun Institute of Artificial Intelligence\\
{\small shenzhaolong@buaa.edu.cn, kaichen@zgci.ac.cn}
}

\begin{document}
\maketitle

\begin{abstract}
Real-world robot reinforcement learning (RL) leverages learned rewards to improve
sample efficiency under sparse terminal feedback.
Yet learned progress (LP) rewards can be incomplete with respect to physical task completion;
policy optimization can amplify this proxy--completion mismatch,
yielding policies with high reward but low success.
We formalize the weight in LP reward shaping as \emph{reward pressure} and
introduce \emph{reward-pressure response} to systematically characterize the resulting changes
in policy reliability under increasing reward pressure.
Building on extensive real-world training and evaluation
across 3 structurally distinct manipulation tasks, 
our evaluation integrates online controlled RL sweeps, 
static proxy diagnostics, fixed-data offline RL screening, 
and controlled reward contrasts using privileged diagnostics (PD) reward.
We find that acceptable pressure boundaries decrease as ambiguity in completion-critical predicates increases.
Retrospectively, offline RL screening can substantially reduce online robot validation 
workload by pruning invalid pressure configurations.
Matched LP--PD recovery profiles further localize plausible LP failure sources, 
providing actionable insights for completion-aware reward redesign.
Our findings demonstrate that learned-reward reliability is not
an intrinsic model property, 
but a task-dependent behavior emerging from the interplay of proxy incompleteness, 
reward pressure, and task completion structure.
\end{abstract}

\section{Introduction}

\begin{figure*}[!t]
  \centering
  \includegraphics[width=\textwidth]{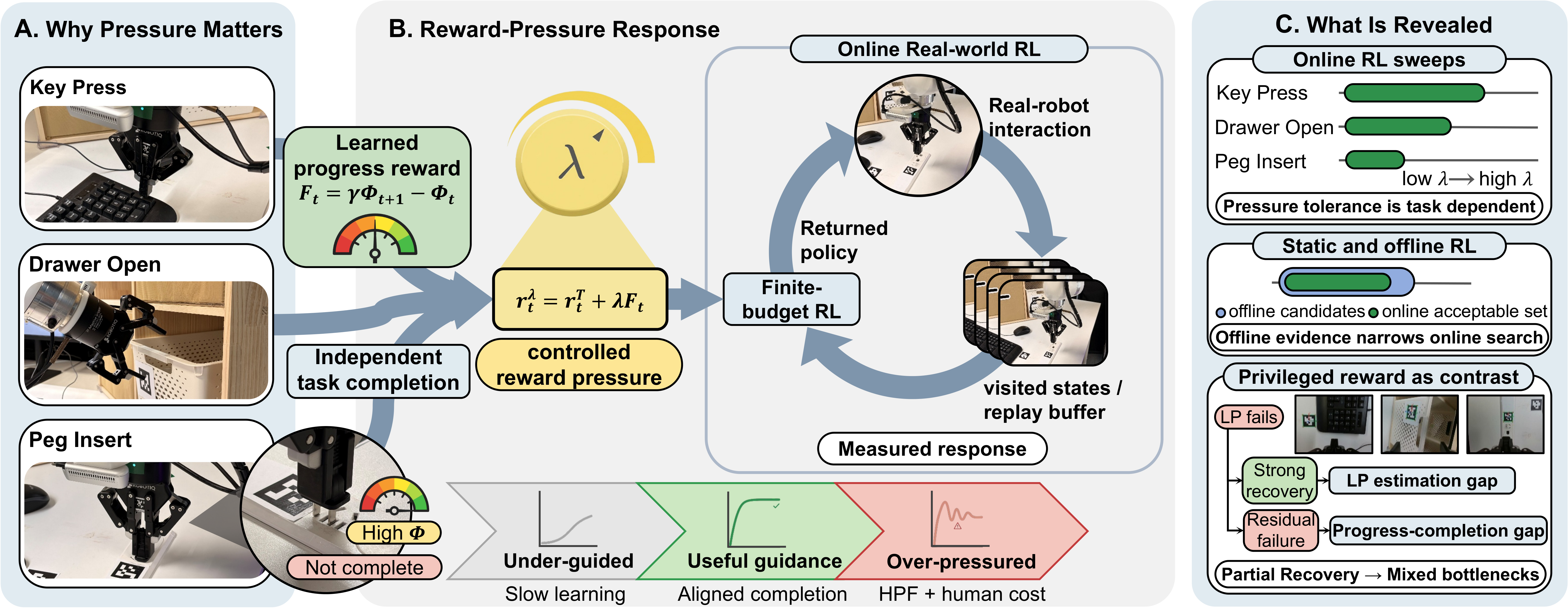}
  \caption{Overview of reward-pressure response in real-world robot reinforcement learning (RL).
(A) Learned progress (LP) may omit completion-critical predicates.
(B) Sweeping pressure $\lambda$ exposes under-guided, useful, and over-pressured regimes, including high-LP physical failures (HPFs).
(C) Online sweeps define acceptable pressure sets, fixed-data screening narrows candidates, and privileged diagnostics (PD) localize failures.}
  \label{fig:reward-pressure-overview}
\end{figure*}

Real-world robot reinforcement learning (RL) is a practical post-training tool for improving manipulation
policies on physical robots~\citep{Levine2016,Kalashnikov2018,Yang2024RoboFuME}.
A central bottleneck is feedback efficiency.
Sparse terminal rewards directly encode physical task completion but provide
little intermediate guidance, while every rollout, reset,
and intervention consumes robot runtime and operator
effort~\citep{Kober2013,Ibarz2021TrainRobot,Luo2024SERL,Luo2024HILSERL}.
Learned reward models address this by providing dense feedback from
deployable observations~\citep{Ma2022VIP,Ma2023LIV,Sontakke2023RoboCLIP,
Baumli2023VLMRewards,Tan2025RoboDopamine}.
A common formulation uses a learned progress (LP) model to define the potential
in potential-based reward shaping (PBRS),
with an independent terminal reward anchoring physical completion.
We scale the contribution of the LP potential by a coefficient
$\lambda$,
which we call \emph{reward pressure}.

Under standard PBRS assumptions,
including correct treatment of terminal potentials in episodic tasks,
scaling the potential preserves the task-optimal policy
set~\citep{Ng1999,Wiewiora2003,Devlin2012,Grzes2017}.
However,
policy invariance is not finite-training reliability:
under function approximation,
finite interaction,
and off-policy replay,
reward scale can alter credit assignment,
visited-state coverage,
and the policy ultimately returned by the learner.
Because LP remains a proxy for physical completion,
varying $\lambda$ changes how strongly its unresolved completion information
shapes updates and data collection.
We call the resulting system-level change the
\emph{reward-pressure response}.
Intuitively, moderate pressure can guide learning, 
whereas excessive pressure can produce high predicted progress without 
physical completion~\citep{Amodei2016,Skalse2022RewardHacking,Pan2022RewardMisspecification}. 
We refer to such cases as \emph{high-LP physical failure} (HPF) episodes.

This sensitivity makes reliable pressure selection a nontrivial, 
task-dependent empirical problem.
Existing learned-reward evaluations typically assess static trajectory rankings or
downstream learning at one or a few selected weights.
They do not systematically characterize how learning time,
final independent success,
the online HPF rate,
and intervention rate change over a pressure grid.
To fill this gap,
we study 3 tasks that contrast a direct discrete
event in Key Press,
ordered and maintained engagement in Drawer Open,
and contact-constrained completion in Peg Insert.
The selection contrasts completion structures under a shared robot and learner.
Within each task,
we fix the LP,
learning protocol,
and interaction budget and vary reward pressure over a shared grid.
Tested pressures satisfying reliability criteria form an
\emph{empirical acceptable pressure set} for each task.
Across studied tasks,
the observed acceptable pressure boundaries are ordered consistently with
increasing completion-predicate ambiguity.
This ordering motivates a broader hypothesis for other manipulation tasks.

We combine online controlled RL pressure sweeps with static LP diagnostics,
fixed-data offline RL screening,
and matched privileged diagnostics (PD) reward contrasts to measure,
narrow,
and localize LP failures.
Together, these stages form an evaluation pipeline that can be applied to other tasks.
Three research questions (RQs) organize our findings and contributions.

\textbf{RQ1 (Closed-loop pressure response):}
How does the reward-pressure response vary across task completion structures?
Through extensive real-world training and evaluation,
we map task-dependent empirical acceptable pressure sets and efficiency--reliability
trade-offs relative to the terminal-only (T-only) and default
$\lambda=1$ reward conditions.

\textbf{RQ2 (Interaction-efficient pressure selection):}
How far can static LP diagnostics and fixed-data offline RL narrow online
validation?
Static proxy diagnostics expose proxy risk,
while offline screening narrows the pressure grid before closed-loop validation.
Retrospectively,
this screening would reduce the online candidate validation by
\textbf{38.1\%}.

\textbf{RQ3 (Failure localization):}
How do matched LP--PD recovery profiles localize plausible failure sources?
Recovery and residual failure distinguish dominant LP-estimation limitations
from remaining progress--completion gaps,
providing direct guidance for more completion-aware LP models.

\section{Related Work}

\subsection{Real-World Robot RL with Learned Rewards}

Real-world robot RL frameworks boost sample efficiency by coupling off-policy optimization with
demonstration datasets, reset automation, or human intervention.
SERL integrates off-policy RL with reward and reset tooling;
RoboFuME combines offline pretraining,
vision--language-model (VLM) reward classification,
and reset-free fine-tuning;
and HIL-SERL uses human interventions for precise
manipulation~\citep{Luo2024SERL,Yang2024RoboFuME,Luo2024HILSERL}.
These systems primarily target end-to-end training efficiency.

A complementary line of work targets dense reward specification through learned
visual representations and pretrained VLMs.
VIP and LIV learn control-oriented value representations from action-free videos;
RoboCLIP and VLMRewards score rollouts relative to video demonstrations or
language-specified goals;
and GVL treats VLMs as in-context temporal-value
estimators~\citep{Ma2022VIP,Ma2023LIV,Sontakke2023RoboCLIP,
Baumli2023VLMRewards,Ma2024GVL}.
Recent robotics-oriented methods improve reward reliability through failure
prompts, multi-view step-aware process modeling, near-miss negatives,
or confidence-gated reference
matching~\citep{Yang2024Adapt2Reward,Tan2025RoboDopamine,
Lee2026RoboReward,Yang2026RARM}.
Robo-Dopamine, RoboReward, and RARM additionally evaluate
learned-reward-driven RL on physical
robots~\citep{Tan2025RoboDopamine,Lee2026RoboReward,Yang2026RARM}.

\subsection{Reward Shaping and Learned-Reward Reliability}

Separate from reward construction,
theoretical and cross-domain work studies when shaping is valid
and how learned rewards behave as proxy objectives under optimization.
In episodic PBRS,
terminal potentials require explicit handling to preserve the classical
policy-invariance guarantee~\citep{Grzes2017}.
Crucially, this theoretical guarantee only addresses the formal validity of 
shaping formulations, and does not account for whether 
LP potentials serve as trustworthy proxies for real physical task completion.
Prior work also adapts how strongly a shaping reward is used.
Hu et al. formulate shaping utilization as a bi-level optimization problem:
an inner loop optimizes the policy under shaped rewards,
while an outer loop learns a parameterized shaping-weight function against
the true task return~\citep{Hu2020LearningShaping}.
Although effective in simulation,
directly carrying this to real-world robot RL would require
additional policy updates and true-reward evaluations under costly physical
interaction,
and safety constraints.
Beyond robotics,
reward overoptimization has been studied in large-language-model alignment.
In a reinforcement-learning-from-human-feedback-style synthetic-feedback setting,
Gao et al. measure how gold-standard reward changes as optimization against
a fixed proxy intensifies~\citep{Gao2023RewardOveroptimization}.
Fluri et al. further show that low reward-model error on the original data
distribution need not imply low policy regret after optimization-induced
distribution shift~\citep{Fluri2025Perils}.

Prior work advances reward construction and robot-RL efficiency,
but does not characterize pressure-conditioned closed-loop reliability across
real-robot task structures or connect it to candidate screening and diagnostic
recovery profiles.

\section{Reward-Pressure Response}
\label{sec:formulation}

\subsection{Proxy Progress,
Physical Completion,
and HPF}

Given task $\tau$,
the LP model maps accessible sensory observations $s_t$ to a continuous potential
$\Phi_\tau^{\mathrm{LP}}(s_t)\in[0,1]$;
we shorthand $\Phi_t^{\mathrm{LP}}:=\Phi_\tau^{\mathrm{LP}}(s_t)$ for a fixed task.
This signal provides dense intermediate guidance that is unavailable from
sparse physical-completion feedback,
but a high LP value alone cannot guarantee valid task completion.
LP can assign similar progress to states that differ on
\emph{completion-critical predicates}:
binary event- or history-dependent conditions required for physical completion,
such as registered actuation,
maintained engagement,
or valid-angle insertion to target depth.
For task $\tau$ and episode $e$,
let $c_\tau(e)\in\{0,1\}$ be the fixed physical-completion label,
defined independently of LP and PD and shared across reward conditions.
Operationally,
a predicate is unresolved by LP when predicate-violating near misses can still
enter its high-progress region.
We use this qualitative notion of predicate ambiguity to interpret the cross-task ordering of acceptable pressure boundaries.

\begin{figure}[!b]
  \centering
  \includegraphics[width=0.9\linewidth]{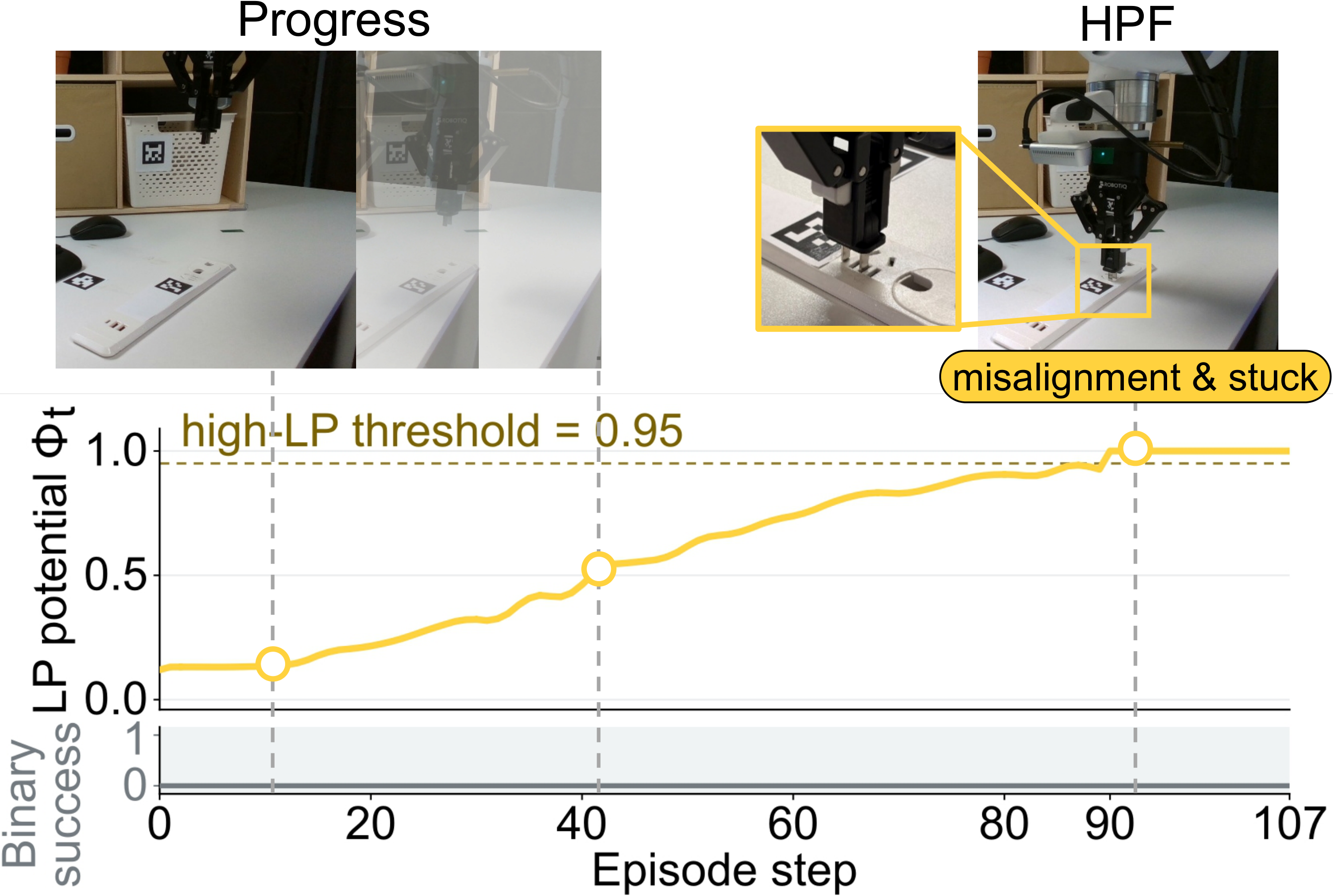}
  \caption{High-LP physical failure (HPF): the learned progress (LP) signal enters the high-LP region while the independent completion criterion is not satisfied.
In Peg Insert, the peg is misaligned with the socket and becomes stuck.}
  \label{fig:hpf-episode-anatomy}
\end{figure}

Because $c_\tau(e)$ records only physical completion,
it cannot reveal whether a failed episode nevertheless received high
progress from the LP signal used for shaping.
We therefore measure this proxy--completion mismatch using the
task LP potential.
Let $q_\tau^{\mathrm{LP}}$ denote the high-LP threshold and
$W_\tau(e)$ denote the progress-source-independent interval from the first task-specific completion
attempt to episode termination.
The HPF indicator is
\begin{equation}
\begin{aligned}
  H_\tau(e)
  =
  \mathbf{1}[c_\tau(e)=0]
  \mathbf{1}\!\left[
    \max_{t\in W_\tau(e)}
    \Phi_\tau^{\mathrm{LP}}(s_t)\geq q_\tau^{\mathrm{LP}}
  \right].
\end{aligned}
\end{equation}
Thus, $H_\tau(e)=1$ only when an episode fails physically yet enters the
high-LP region within the failure-relevant window.
Figure~\ref{fig:hpf-episode-anatomy} illustrates this distinction.

This episode-level audit exposes disagreement between proxy progress and
physical completion.
We test such amplification through the pressure-conditioned learning
response defined next.

\subsection{Reward Pressure under Finite-Budget Learning}

For transition $t$,
let $\gamma\in(0,1)$ denote the discount factor and
$r_t^T$ denote the unit terminal completion reward.
We use the done-masked PBRS rule
\begin{equation}
\begin{aligned}
  m_t &= 1-\mathbf{1}[\mathrm{done}_t],\\
  F_t^{\mathrm{LP}}
    &= \gamma m_t\Phi_{t+1}^{\mathrm{LP}}-\Phi_t^{\mathrm{LP}},\\
  r_t^\lambda
    &= r_t^T+\lambda F_t^{\mathrm{LP}},
    \qquad \lambda\geq0.
\end{aligned}
\label{eq:pressure_reward}
\end{equation}
The mask sets the successor-potential contribution to zero on every
episode-ending transition.
The coefficient $\lambda$ is defined as \emph{reward pressure}:
it changes the influence of the
normalized LP reward without changing the LP model or the physical task reward.
Increasing pressure can strengthen dense credit assignment.
But it can also make residual progress--completion mismatch more influential
during finite RL training.

For an episode of $H$ transitions,
$m_t=1$ for $t<H-1$ and $m_{H-1}=0$.
Let
$G_H^\lambda=\sum_{t=0}^{H-1}\gamma^t r_t^\lambda$
denote the discounted episodic return under reward pressure $\lambda$,
and 
$G_H^T=\sum_{t=0}^{H-1}\gamma^t r_t^T$
denote the corresponding terminal-reward return.
The shaping return telescopes to
\begin{equation}
\begin{gathered}
  \sum_{t=0}^{H-1}\gamma^tF_t^{\mathrm{LP}}
    =-\Phi_0^{\mathrm{LP}},\\
  G_H^\lambda
    =G_H^T-\lambda\Phi_0^{\mathrm{LP}},
\end{gathered}
\label{eq:terminal_correct_telescoping}
\end{equation}
where $\Phi_0^{\mathrm{LP}}$ is the frozen LP potential at the initial observation.
For correctly terminated episodes,
$-\lambda\Phi_0^{\mathrm{LP}}$ is a policy-independent offset under standard
PBRS assumptions and a shared policy-independent initial-state
distribution~\citep{Ng1999,Wiewiora2003,Devlin2012,Grzes2017}.
Thus, changing pressure preserves ideal complete-return policy ordering,
making Equation~\ref{eq:terminal_correct_telescoping} an ideal null model.

However, PBRS policy invariance does not imply identical finite-training
trajectories and returned policy at every pressure.
Considering the off-policy nature of real-world RL,
each update depends on a replay buffer containing data from current and
earlier policies:
\begin{equation}
\begin{gathered}
  \theta_{k+1}^\lambda
  =\mathcal U(\theta_k^\lambda,\mathcal D_k^\lambda;r^\lambda),
  \qquad
  \Delta\mathcal D_{k+1}^\lambda
  \sim d^{\pi_{\theta_{k+1}^\lambda}},
\end{gathered}
\end{equation}
where $k$ indexes learner updates,
$\theta_k^\lambda$ parameterizes the current policy,
$\mathcal U$ is the finite actor--critic update,
$\mathcal D_k^\lambda$ is the replay buffer,
and $d^\pi$ is the policy-induced data distribution from which
$\Delta\mathcal D_{k+1}^\lambda$ is newly collected.
Pressure therefore acts through two coupled channels:
$\lambda$ rescales the LP-derived update targets
(\emph{update channel}) and,
through the resulting policy,
changes the data entering future replay
(\emph{data channel}).
Finite updates and function approximation can consequently yield different
returned policies without violating ideal PBRS policy invariance.

For qualitative interpretation,
we consider a local first-order comparison at a fixed learner state and replay
distribution between terminal-reward-aligned local behavior $\pi_T$ and
LP-aligned local behavior $\pi_{\mathrm{LP}}$.
Let $\Delta_T>0$ denote the terminal-reward contribution favoring $\pi_T$ over
$\pi_{\mathrm{LP}}$,
and let $\Delta_{\mathrm{LP}}>0$ denote the opposing LP contribution per unit pressure.
Under a local additive approximation,
the update margin favoring $\pi_{\mathrm{LP}}$ is
\begin{equation}
\begin{gathered}
  M_\lambda=\lambda\Delta_{\mathrm{LP}}-\Delta_T,\\
  M_\lambda>0
  \Longleftrightarrow
  \lambda>\lambda_{\mathrm{bal}}
  :=\frac{\Delta_T}{\Delta_{\mathrm{LP}}}.
\end{gathered}
\label{eq:false_progress_margin}
\end{equation}
Thus, $M_\lambda>0$ means that the local update favors
$\pi_{\mathrm{LP}}$ over $\pi_T$.
If $\pi_{\mathrm{LP}}$ attains high LP without physical completion,
this reversal provides a possible finite-learning mechanism for false progress.
Because the two contributions depend on completion-event coverage,
LP error,
and replay composition,
$\lambda_{\mathrm{bal}}$ is a state-dependent conceptual balance point.
Only the online sweep determines whether and where such a shift occurs.

To measure this system-level response,
we fix task $\tau$, the LP, learner, initialization,
and interaction budget and define the \emph{reward-pressure response} as
\begin{equation}
  \mathcal R_\tau(\lambda)
  =
  \bigl(
    S_\tau(\lambda),
    \operatorname{HPF}_\tau(\lambda),
    I_\tau(\lambda),
    T_\tau(\lambda)
  \bigr),
\label{eq:reward_pressure_response}
\end{equation}
where $S_\tau$ is independent success,
$\operatorname{HPF}_\tau$ is the online HPF rate,
$I_\tau$ is human intervention rate, and
$T_\tau$ is time to stable reference success for the finite-budget returned policy.

\subsection{Evidence Roles and Diagnostic Scope}

Reward-pressure response in
Equation~\ref{eq:reward_pressure_response}
is the primary closed-loop empirical object.
The four evidence sources play complementary roles around this response:
static and fixed-data analyses provide pre-online diagnosis and screening,
the online sweep estimates the response and its acceptable pressure set,
and matched PD contrasts help interpret the failures it reveals.

Before policy optimization,
static diagnostics evaluate ordinary success--failure separation using LP
AUROC and probe progress--completion mismatch using the high-LP rate in near-miss episodes.
Fixed-data offline RL introduces pressure-dependent optimization under shared
transition buffer and screens candidate pressures for online validation.
Online RL activates both update and data channels and directly measures
$\mathcal R_\tau(\lambda)$.
Finally,
matched LP--PD contrasts replace the progress-information source while holding
the remaining protocol fixed,
thereby localizing plausible sources of failure in the measured response.

To quantify the matched contrast,
we define the direction-aligned recovery profile
\begin{equation}
\begin{aligned}
  \mathcal P_\tau^{\mathrm{LP}\rightarrow\mathrm{PD}}
  &=
  \bigl(
    S_\tau^{\mathrm{PD}}-S_\tau^{\mathrm{LP}},\\[-2pt]
  &\qquad
    \operatorname{HPF}_\tau^{\mathrm{LP}}
      -\operatorname{HPF}_\tau^{\mathrm{PD}},
    \;
    I_\tau^{\mathrm{LP}}-I_\tau^{\mathrm{PD}}
  \bigr).
\end{aligned}
\label{eq:recovery_profile}
\end{equation}
Each component is oriented so that a positive value indicates improvement
under PD.
The recovery pattern then provides diagnostic evidence:
broad recovery across metrics points to the LP signal as the dominant
limitation,
whereas partial or metric-specific recovery leaves completion-representation
and control limitations unresolved.

\section{Experiments}
\label{sec:experiments}

\subsection{Experimental Setup}

\subsubsection{Tasks and Independent Completion}

We study Key Press,
Drawer Open,
and Peg Insert,
which instantiate direct-event,
staged,
and contact-constrained completion structures
(Table~\ref{tab:task_structure}).
Each task uses a fixed physical-completion criterion defined independently.
Satisfying this criterion yields unit terminal reward and determines the
independent evaluation label.
\begin{table}[t]
  \centering
  \setlength{\tabcolsep}{1mm}
  \begingroup
  \tablebodyfont
  \begin{tabular}{@{}>{\raggedright\arraybackslash}p{0.19\columnwidth}
                  >{\raggedright\arraybackslash}p{0.37\columnwidth}
                  >{\raggedright\arraybackslash}p{0.36\columnwidth}@{}}
    \toprule
    Task & Completion criterion & Near miss \\
    \midrule
    Key Press
      & Registered target-key actuation
      & Unregistered or non-target actuation \\
    Drawer Open
      & Grasp--pull to target displacement
      & Failed grasp or early release \\
    Peg Insert
      & Valid-angle insertion to target depth
      & Wrong-angle or jammed insertion \\
    \bottomrule
  \end{tabular}
  \endgroup
  \caption{Task completion criteria and representative near misses.}
  \label{tab:task_structure}
\end{table}

\begin{figure}[t]
  \centering
  \includegraphics[width=0.94\linewidth]{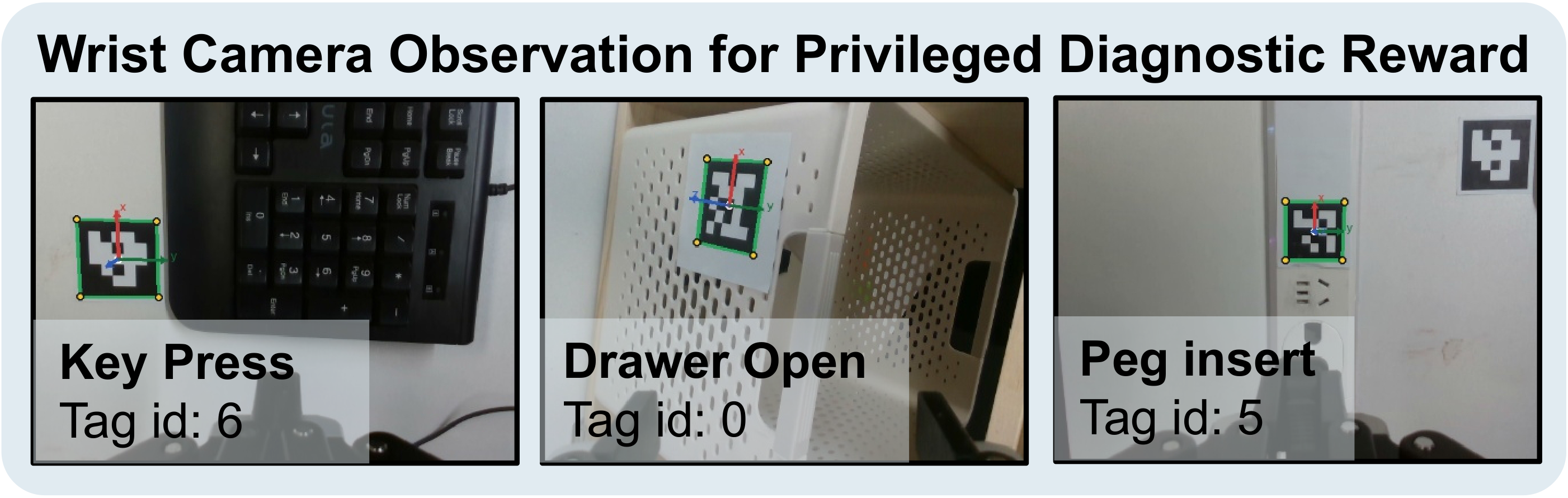}
  \caption{Task-specific AprilTag observations used to construct privileged diagnostics (PD) from geometric progress.}
  \label{fig:pd-construction}
\end{figure}

\subsubsection{Robot, Policy, and Controlled Factors}

All experiments are conducted on a Franka Research 3 robot with a Robotiq
2F-85 gripper.
The policy maps side- and wrist-camera RGB observations and proprioception to
Cartesian pose increments issued at 12\,Hz to a Cartesian impedance controller.
We use a ConRFT-style actor--critic~\citep{Nakamoto2023CalQL,Chen2025ConRFT}.
All offline policy training uses a task-specific buffer of 40 successful
demonstration trajectories.
For online runs,
the actor is initialized by behavior cloning (BC) and the critic by Cal-QL.
Online fine-tuning uses TD Q-learning,
while the actor objective combines Q maximization with BC on
demonstration and corrective-intervention data.
The Q and BC terms are weighted by $1.0$ and $0.3$, respectively.
Checkpoints are saved every 500 learner updates,
corresponding to 1500 robot interaction steps.
The learner, actor, and reward model run on a cloud server with eight NVIDIA A800 GPUs, 
with commands sent over LAN to a robot-side NUC for execution.

\subsection{Reward Conditions}

\subsubsection{Terminal-Only and Learned-Progress Shaping}

The T-only condition uses only the unit terminal completion reward.
For LP,
we full-parameter fine-tune an open-source 8B-parameter general reward
model (GRM)~\citep{Tan2025RoboDopamine}
on 100 successful trajectories per task and freeze it before RL.
For Drawer Open,
gripper events partition trajectories into stage-conditioned subsets for
GRM fine-tuning and scoring.
The GRM maps side- and wrist-camera observations,
robot-state,
and task context to a scalar score,
which is normalized to the frozen potential
$\Phi_\tau^{\mathrm{LP}}\in[0,1]$.
After each online episode,
frames are batch scored and transitions are relabeled using
Eq.~\ref{eq:pressure_reward} before replay insertion.

\subsubsection{AprilTag-Based Privileged Geometry for PD}

We instantiate PD with AprilTag-based privileged geometry,
replacing LP with normalized AprilTag goal-pose progress.
For each task $\tau$,
\begin{equation}
\begin{aligned}
  d_t
  &=\left\|p_{\mathrm{tag}}(t)-p_{\mathrm{goal},\tau}\right\|_2,\\
  \Phi^{\mathrm{PD}}(s_t)
  &=1-\operatorname{clip}\!\left(\frac{d_t}{d_0+\epsilon},0,1\right),
\end{aligned}
\label{eq:pd_potential}
\end{equation}
where $p_{\mathrm{tag}}(t)$ is the detected tag-center position 
and $p_{\mathrm{goal},\tau}$ the fixed completion position for task $\tau$,
both in a common calibrated frame;
$d_0$ is the initial distance and $\epsilon>0$ is a numerical stabilizer.
PD reuses Eq.~\ref{eq:pressure_reward} with
$\Phi^{\mathrm{LP}}$ replaced by $\Phi^{\mathrm{PD}}$.
Figure~\ref{fig:pd-construction} shows the task-specific tag placements.

\subsection{Evaluation Protocols and Metrics}

\subsubsection{Static LP Diagnostics}
Before policy optimization,
for each task we evaluate the frozen LP on 40 successful and 40 failed
trajectories,
plus a separate set of 40 near-miss failures.
Each trajectory's static LP score is the maximum normalized LP potential
observed along its execution.
Using these static LP scores,
we compute success--failure AUROC over the successful and failed trajectories,
with ties counted as one half.
We define the task-specific high-LP threshold $q_\tau^{\mathrm{LP}}$ as the 5th percentile of
successful trajectory scores,
so that approximately 95\% of successful trajectories score at or above it.
The near-miss high-LP rate is the fraction of near-miss trajectories whose
static LP scores are at or above this success-calibrated threshold.
AUROC evaluates ordinary success--failure ranking,
whereas the near-miss high-LP rate probes completion-critical LP ambiguity.

\subsubsection{Fixed-Data Offline RL Screening}
We perform offline screening across the pressure grid
$\Lambda=\{0,0.1,0.3,0.5,1,3,5,10\}$.
This set contains the terminal-only (T-only) baseline 
$\lambda=0$ and positive shaping weights covering two full orders of magnitude, 
with the training dataset, learner architecture, 
total update budget, and evaluation protocol held fixed across all conditions.
For each task--pressure cell,
we train 3 independent Cal-QL policies for 20,000 gradient updates on a
task-specific buffer of 40 successful demonstration trajectories
and evaluate each returned policy over 40 no-intervention episodes.

Using mean no-intervention success across 3 fixed-data runs,
we retain the largest pressure attaining maximum offline success and all lower
tested pressures as a downward-closed candidate envelope.
We report its pruning ratio,
recall of online acceptable pressures,
and retained risk rate,
the fraction of retained pressures that later violate the closed-loop
reliability criteria.

\subsubsection{Closed-Loop Online Sweep}
We evaluate the same pressure grid $\Lambda$ using real-world closed-loop
online RL.
All runs use the BC-actor and Cal-QL-critic initialization described above
and the same task-specific buffer of 40 demonstration trajectories.
For each task--pressure cell,
we run online RL with 3 independent seeds and evaluate each final
checkpoint over 40 no-intervention episodes.
This yields 72 T-only and LP runs
(3 tasks $\times$ 8 reward conditions $\times$ 3 seeds).

A task--pressure cell is accepted only if all three criteria in
Table~\ref{tab:operating-rule} pass.
Final independent success is primary:
the $0.95$ threshold lies approximately 5 percentage points below the
near-ceiling T-only reference ($0.992$--$1.000$),
whereas the $0.50$ ceilings on online HPF and intervention rates serve as
permissive guardrails.
\begin{table}[t]
  \centering
  \setlength{\tabcolsep}{1mm}
  \begingroup
  \tablebodyfont
  \begin{tabular}{@{}p{0.45\columnwidth}cp{0.34\columnwidth}@{}}
    \toprule
    Metric & Direction & Passing criterion \\
    \midrule
    Final independent success & $\uparrow$ & Mean $\geq 0.95$ \\
    Online HPF rate & $\downarrow$ & Mean $\leq 0.50$ \\
    Intervention rate & $\downarrow$ & Mean $\leq 0.50$ \\
    \bottomrule
  \end{tabular}
  \endgroup
  \caption{Three-metric acceptance rule.
  Success is primary; a task--pressure cell is accepted only when the
  success criterion and both auxiliary guardrails pass.}
  \label{tab:operating-rule}
\end{table}

\begin{figure*}[!t]
  \centering
  \includegraphics[width=0.8844\textwidth]{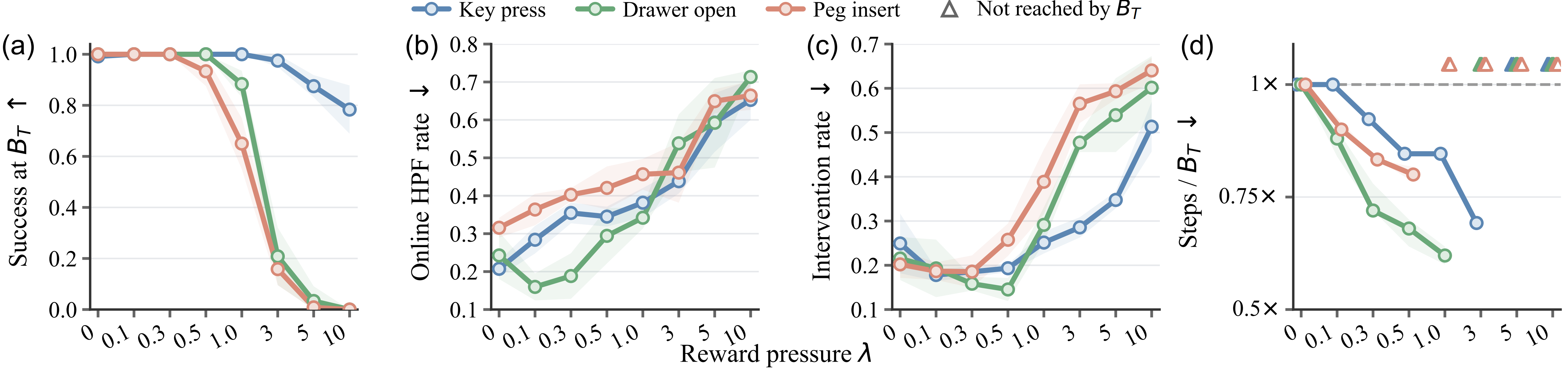}
  \caption{Reward pressure response.
(a)--(c) Final independent success, online HPF rate, and intervention rate
(mean $\pm$ one sample standard deviation over three runs).
(d) Normalized time to two consecutive terminal-only (T-only) reference successes;
open triangles denote right-censored runs.
Acceptance follows the across-run mean criteria in
Table~\ref{tab:operating-rule}.}
  \label{fig:online-pressure-response}
\end{figure*}

For each task,
$B_T$ denotes the T-only online-training budget measured in robot interaction
steps.
We report final independent success,
online HPF rate,
intervention rate,
and time to T-only reference success.
For task $\tau$,
reward condition $\kappa$ (reward source and pressure),
and run $j$,
let $\mathcal E_{\tau,\kappa,j}$ contain all online-training episodes over
$[0,B_T]$ and all independent checkpoint-evaluation episodes.
Let $D_\kappa=\mathrm{LP}$ for T-only and LP conditions and
$D_\kappa=\mathrm{PD}$ for PD conditions.
We use $H_{\tau,D_\kappa}$ for the source-specific version of the HPF
indicator in the Reward-Pressure Response section.
The conditional online HPF rate among failed episodes is
\begin{equation}
\operatorname{HPFRate}_{\tau,\kappa,j}
=
\frac{
  \sum_{e\in\mathcal E_{\tau,\kappa,j}}H_{\tau,D_\kappa}(e)
}{
  \sum_{e\in\mathcal E_{\tau,\kappa,j}}
  \mathbf 1[c_\tau(e)=0]
}.
\end{equation}
For T-only and LP,
$H_{\tau,D_\kappa}$ uses the frozen LP potential and
$q_\tau^{\mathrm{LP}}$;
for PD,
it uses the PD potential and its success-calibrated threshold
$q_\tau^{\mathrm{PD}}$.
Because the HPF pool spans the learning history,
this metric captures acquisition-time semantic risk rather than final-policy
failure alone.
Intervention rate is the number of intervention steps divided by robot
interaction steps over $[0,B_T]$.
Time to reference is the robot-interaction step of the earlier checkpoint in
the first pair of consecutive evaluations that both reach the T-only reference,
normalized by $B_T$.
Training ends at $B_T$;
unreached runs are right-censored and shown as triangles in
Figure~\ref{fig:online-pressure-response}(d).
For each cell,
we report the mean $\pm$ one sample standard deviation (SD) across 3 runs.

\begin{figure*}[!t]
  \centering
  \includegraphics[width=0.8844\textwidth]{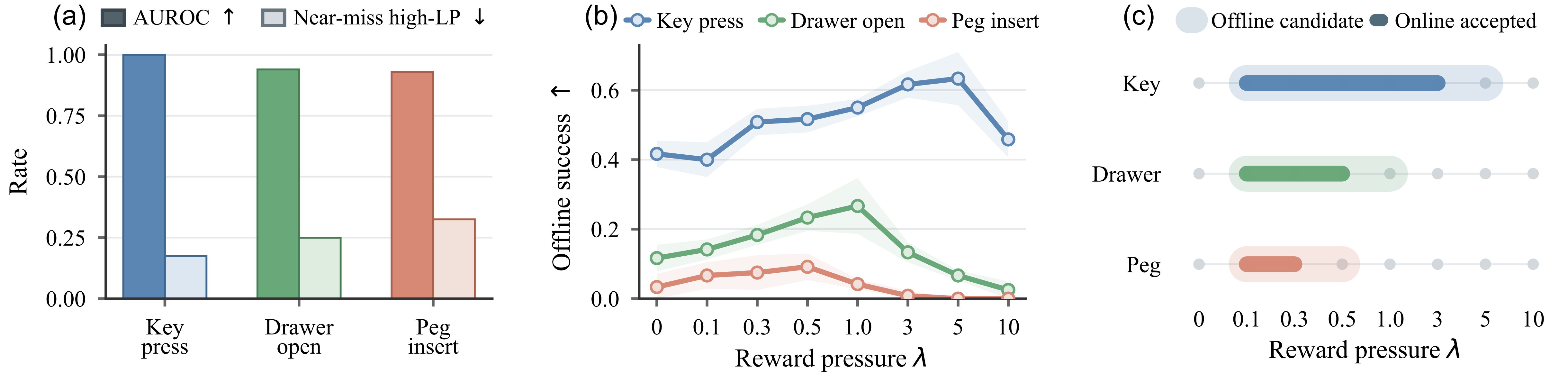}
  \caption{Static and fixed-data offline evidence.
(a) AUROC for success--failure LP ranking and near-miss high-LP rate.
(b) Fixed-data offline RL success defines task-specific pressure cutoffs
(mean $\pm$ one sample standard deviation over three runs).
(c) Offline candidates (light) versus online accepted cells (dark);
$\lambda=0$ is shown as a reference.}
  \label{fig:static-offline-diagnostics}
\end{figure*}

\subsubsection{Matched LP--PD Diagnostic Contrast}
We use the preceding LP sweep to select one diagnostic pressure per task at
which the LP condition shows clear reliability degradation:
$\lambda=5$ for Key Press,
$\lambda=3$ for Drawer Open,
and $\lambda=1$ for Peg Insert.
These failing operating points enable controlled investigation 
into the root drivers of proxy-completion mismatch.

At each selected pressure,
we run 3 paired PD replicates that replace the LP potential with the PD
potential.
Each pair shares the learner seed and initialization checkpoint of its
corresponding LP run,
while pressure,
interaction budget,
completion labeling,
and evaluation protocol remain fixed.
HPF uses the same source-specific rule,
physical-failure label,
and execution window defined above.
These 9 PD runs bring the total to 81 real-world online RL runs and form a
diagnostic contrast at one pressure per task.

We report the absolute PD outcomes and the direction-aligned recovery profile
defined in Equation~\ref{eq:recovery_profile}:
PD$-$LP for success and LP$-$PD for HPF and intervention rates,
thus positive values indicate recovery under PD.
Broad recovery implicates the LP information source,
whereas persistent or metric-specific deficits indicate residual or mixed
progress--completion and control limitations.

\section{Results and Analysis}
\label{sec:results}

\subsection{RQ1:
How Does Reward-Pressure Response Vary Across Task Completion Structures?}

All T-only conditions yield task-completing policies and satisfy the
acceptance criteria,
reaching stable reference success after
7{,}500,
24{,}000,
and 30{,}000 robot interaction steps ($B_T$ )
(approximately 15\,min 35\,s,
54\,min 45\,s,
and 65\,min 5\,s,),
respectively.
Among the tested positive pressures,
the maximum acceptable pressure decreases from
$\lambda=3$ for Key Press to
$\lambda=0.5$ for Drawer Open and
$\lambda=0.3$ for Peg Insert
(Figure~\ref{fig:online-pressure-response}).
Thus,
the common default $\lambda=1$ is accepted only for Key Press,
showing that a single shaping weight does not transfer reliably across
completion structures.

The first outside cells make this contraction concrete.
Key Press remains acceptable at $\lambda=3$ but falls outside at $\lambda=5$,
where mean success decreases to 0.875 and HPF rises to 0.593.
Drawer Open first falls outside at $\lambda=1$ with mean success 0.883,
whereas Peg Insert does so at $\lambda=0.5$ with mean success 0.933.
These boundaries align with the completion-critical predicates that apparent
LP progress may leave unresolved:
electronic actuation,
ordered and maintained engagement,
and contact geometry and insertion depth,
respectively.
Across the three tasks,
the maximum tested acceptable pressure decreases as apparent progress leaves
more completion conditions unresolved.
Learned-reward reliability therefore depends jointly on the proxy,
reward pressure,
and task completion structure.

Moderate reward pressure nevertheless improves learning efficiency.
At the maximum tested acceptable pressure for each task,
the median time to reference decreases by approximately
31\%,
32\%,
and 17\% relative to T-only baseline.
Some higher-pressure cells reach the reference earlier but return policies
that fall outside the reliability criteria.
Time to reference therefore measures learning efficiency rather than
acceptability.

\subsection{RQ2: How Far Can Static LP Diagnostics and Fixed-Data Offline RL Narrow Online Validation?}

Having established the closed-loop acceptable sets,
we examine how far cheaper pre-online evidence can narrow their validation.
Success--failure LP AUROC remains high across all tasks
(1.00, 0.94, and 0.93),
while the near-miss high-LP rate increases from 0.175 to 0.250 and 0.325
(Figure~\ref{fig:static-offline-diagnostics}(a)).
The two metrics expose different properties:
AUROC measures ordinary success--failure ranking,
whereas near-miss analysis directly probes whether physically incomplete
boundary cases receive success-comparable progress.
Their combination shows why high overall ranking quality does not remove the
need for completion-boundary auditing.

Fixed-data screening retains maximum pressures of 5, 1, and 0.5,
compared with maximum online acceptable pressures of 3, 0.5, and 0.3.
Each online acceptable set is therefore contained within,
but is strictly smaller than,
its offline candidate envelope.
This contraction is consistent with online learning changing visited states
and replay composition beyond the shared fixed-data support.

Retrospectively,
the online-label-independent screen removes $8/21=38.1\%$ of tested nonzero
cells while retaining all $10/10$ observed acceptable cells.
However,
$3/13=23.1\%$ of the retained cells later fall outside the online criteria.
Thus,
fixed-data screening would reduce robot validation while preserving all
observed acceptable cells,
but retained candidates still require closed-loop testing.

\subsection{RQ3: How Do Matched LP--PD Recovery Profiles Localize Plausible Failure Sources?}

\begin{figure}[!t]
  \centering
  \includegraphics[width=0.9\linewidth]{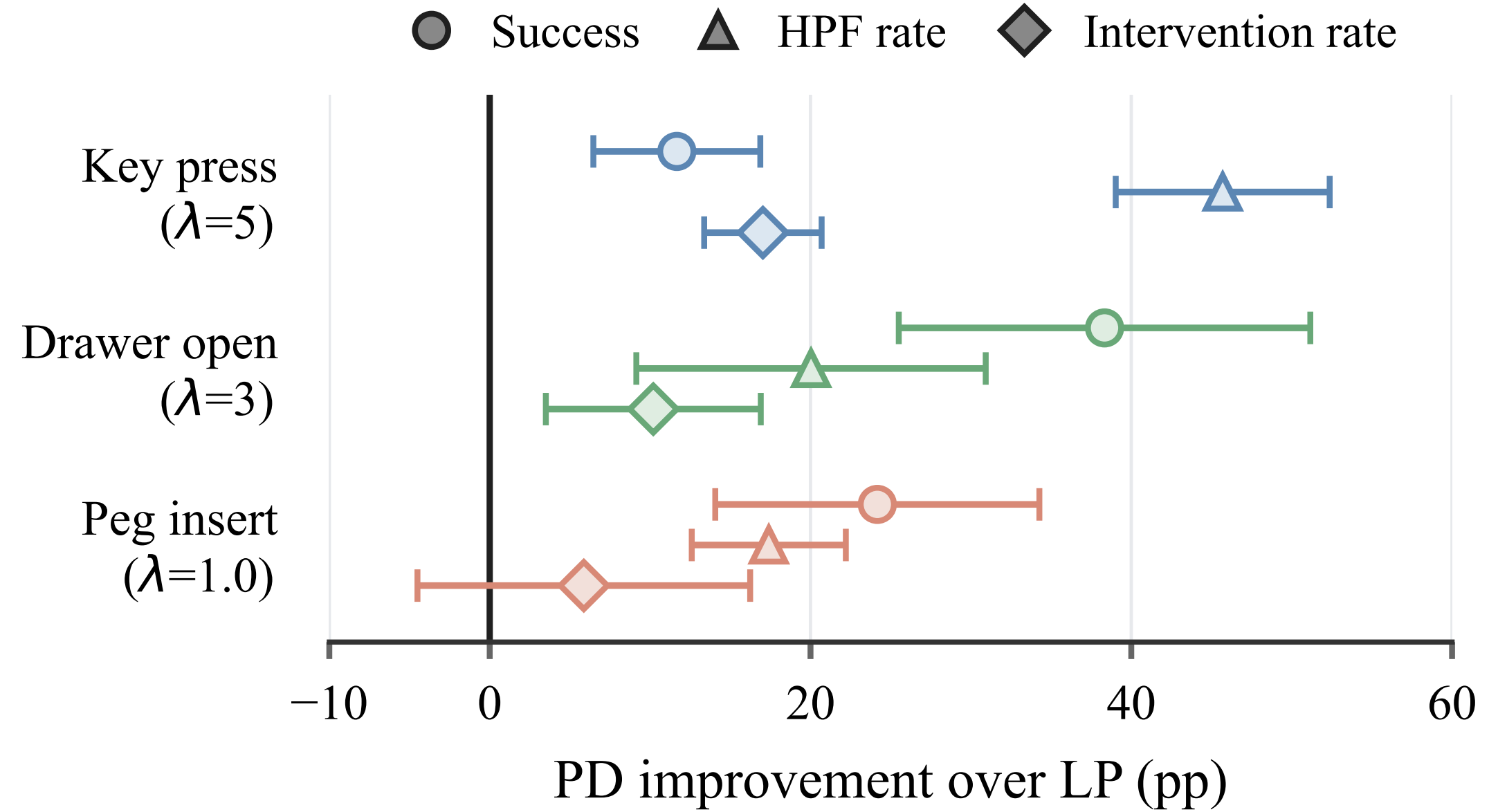}
  \caption{
LP--PD contrast at each task's diagnostic stress pressure.
Positive values favor PD:
PD$-$LP for success and LP$-$PD for online HPF and intervention rates.
Bars show mean $\pm$ one sample standard deviation over three paired runs.
}
  \label{fig:matched-lp-pd-contrast}
\end{figure}

At each task's preselected diagnostic pressure from RQ1,
we replace LP with PD while matching the remaining protocol.
The paired LP--PD differences yield three recovery profiles,
shown in Figure~\ref{fig:matched-lp-pd-contrast}.

\paragraph{Key Press shows broad recovery.}
At $\lambda=5$, 
PD brings consistent improvements across all three reliability metrics:
success rises by 11.7 percentage points (pp), 
HPF rate drops by 45.7 pp, and intervention overhead falls by 17.0 pp. 
Critically, 
the PD policy fully satisfies all three acceptance thresholds. 
Broad recovery is consistent with LP progress-estimation error near the
discrete actuation boundary.

\paragraph{Drawer Open shows partial recovery.}
At $\lambda=3$, PD delivers gains of 38.3 pp for success, 
20.0 pp for HPF rate, and 10.2 pp for intervention frequency. 
Though average success jumps from 0.208 to 0.592, 
the PD configuration still fails to meet the reliability standard. 
Partial recovery indicates that LP conflates geometric advancement with
staged completion,
leaving ordered interaction and sustained engagement insufficiently represented.

\paragraph{Peg Insert shows metric-specific recovery.}
At $\lambda=1$, PD lifts success by 24.2 pp 
and cuts HPF rate by 17.4 pp, 
yet the reduction in intervention burden is merely 5.9 pp—an improvement smaller 
than its sample standard deviation of 10.4 pp. 
The privileged geometric signal effectively corrects coarse positional 
and alignment errors during approach, 
but cannot resolve contact-sensitive fine-tuning burdens,
leaving residual limitations rooted in task geometry or low-level control dynamics.

Together,
the broad,
partial,
and metric-specific recovery profiles narrow the redesign target to
LP estimation,
completion representation,
or residual control,
motivating reward-model retraining with explicit completion supervision and 
near-miss or policy-induced failures as hard negatives.

\section{Conclusion}

We systematically characterize learned rewards as optimization objectives 
through the closed-loop RL reward pressure response. 
The central implication is that policy invariance under terminal-correct PBRS
does not imply finite-training reliability:
reward pressure can alter updates,
policy-induced data,
and the returned policy.
Across the studied tasks, 
acceptable pressure sets narrowed alongside qualitatively greater ambiguity 
in completion-critical predicates. 
This three-task alignment supports the view that learned-reward reliability 
reflects the interaction of proxy quality, 
reward pressure, and task completion structure, 
rather than being intrinsic to the reward model alone.
Our multi-step diagnostic method delivers two practical functions for real-robot RL. 
Static proxy audits and fixed-data offline RL screening preemptively 
expose proxy-completion mismatch and narrow costly online hardware validation. 
Complementary paired LP--PD contrasts further partition plausible failure modes, 
guiding improvements along actionable axes: 
LP estimation, completion representation, 
or mitigation of low-level control bottlenecks.
This study is conducted on a single robotic manipulator over a discrete pressure grid, 
leaving room for broader generalization across platforms 
and adaptive reward pressure tuning for future work.

\section*{Acknowledgments}
This work was conducted at DeepCybo.

\bibliography{reference}

\appendix
\setcounter{figure}{0}
\setcounter{table}{0}
\setcounter{equation}{0}
\renewcommand{\thefigure}{S\arabic{figure}}
\renewcommand{\thetable}{S\arabic{table}}
\renewcommand{\theequation}{S\arabic{equation}}

\captionsetup{font=small,labelfont=bf,skip=5pt}
\setcounter{secnumdepth}{2}
\renewcommand{\arraystretch}{1.14}
\raggedbottom
\twocolumn[{
  \centering{\huge\bfseries Supplementary Material\par}
  \vspace{6pt}\hrule
  \section{Experimental Protocol and Reward Construction}
  \vspace{6pt}
}]

\subsection{Tasks and Observation Streams}

\begin{figure*}[t]
  \centering
  \begin{tabular*}{\linewidth}{@{}l@{\extracolsep{\fill}}l@{}}
    \small\textbf{Key Press} &
      \raisebox{-.5\height}{\includegraphics[width=.874\linewidth]{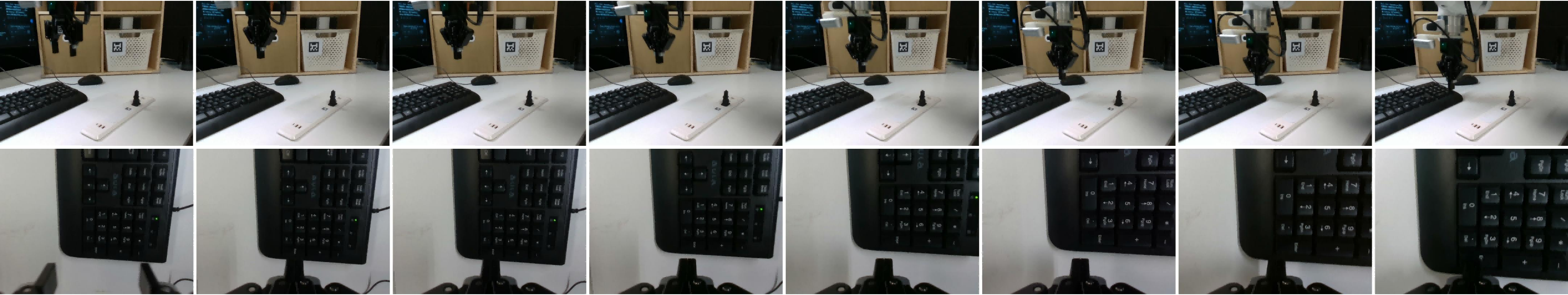}}\\
    \addlinespace[5pt]
    \small\textbf{Drawer Open} &
      \raisebox{-.5\height}{\includegraphics[width=.874\linewidth]{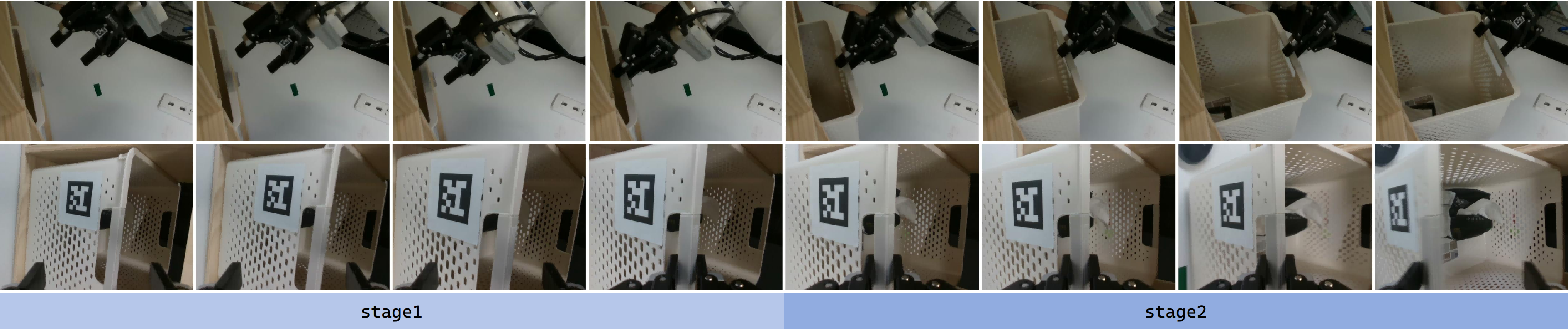}}\\
    \addlinespace[5pt]
    \small\textbf{Peg Insert} &
      \raisebox{-.5\height}{\includegraphics[width=.874\linewidth]{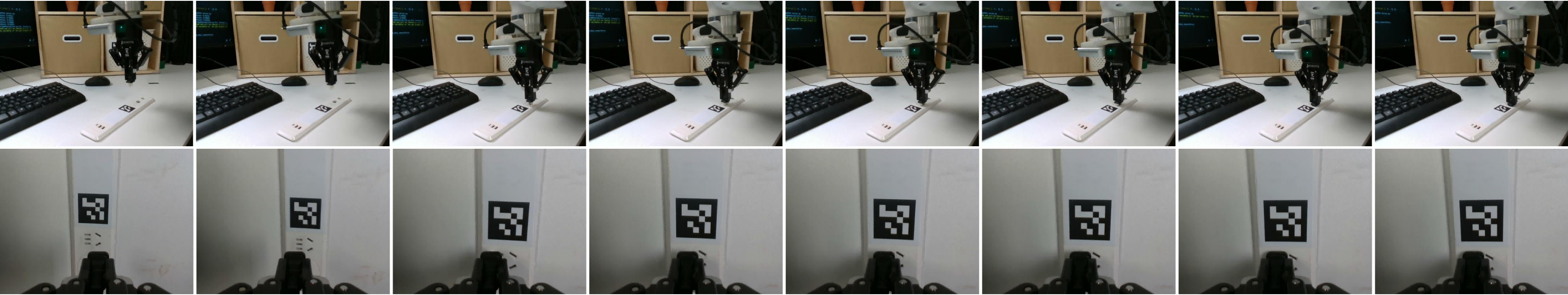}}
  \end{tabular*}
  \caption{Representative real-robot rollout slices in the main-paper task
  order: Key Press (top), Drawer Open (middle), and Peg Insert (bottom).
  Time proceeds from left to right within each strip.
  Key Press and Peg Insert pair the wrist-camera view with external camera~2,
  whereas Drawer Open pairs the wrist-camera view with external camera~1 and
  also marks its two ordered stages.
  The tasks instantiate direct-event, staged, and contact-constrained
  completion, respectively.}
  \label{fig:supp-task-rollout-slices}
\end{figure*}

We use the same task order and completion structures as the main paper:
Key Press requires registered target-key actuation,
Drawer Open requires grasp--pull execution and final displacement,
and Peg Insert requires valid contact geometry and insertion depth.
The physical-completion label is instantiated as follows.
Key Press succeeds when the task interface detects a registered actuation of
the designated target key.
Drawer Open succeeds when the gripper grasps the drawer and pulls it to the
predeclared target displacement;
a calibrated side-camera measurement of an AprilTag attached to the drawer
determines whether this displacement has been reached.
This binary side-camera completion test is separate from the continuous
wrist-camera AprilTag potential used for PD and does not reuse its normalized
score.
Peg Insert succeeds when the peg is fully inserted at a valid angle to the
target depth,
as judged by the operator under the predeclared physical-completion criterion.
Figure~\ref{fig:supp-task-rollout-slices} shows representative paired-camera
rollout slices for the three physical tasks.
These images document the observation streams and task progression;
neither LP nor PD determines the physical-completion label.

\subsection{Robot,
Learner,
and Interaction Protocol}

\begin{figure}[t]
  \centering
  \includegraphics[width=\columnwidth]{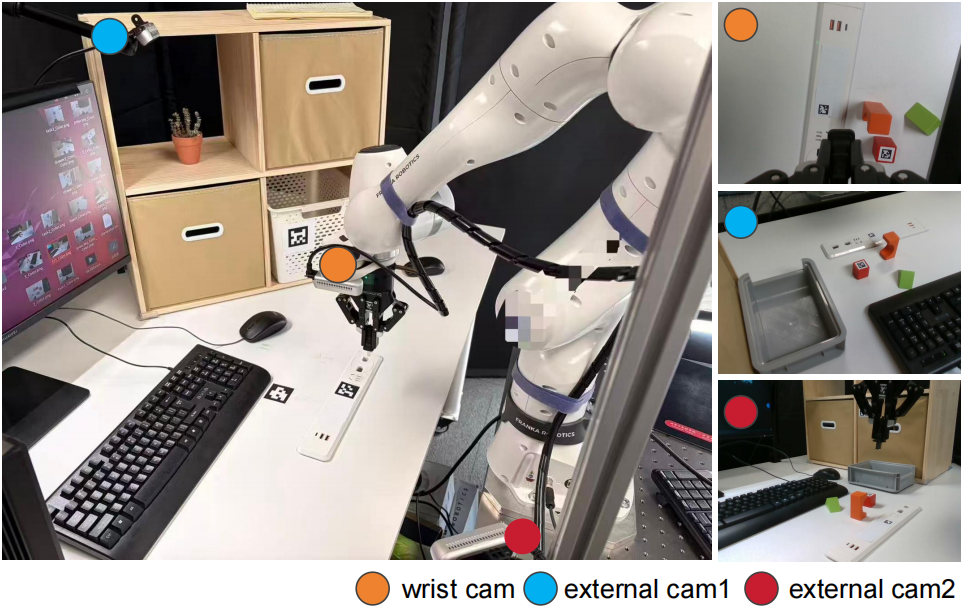}
  \caption{Physical platform, task environment, and camera layout.
  A Franka Research 3 arm with a Robotiq 2F-85 parallel-jaw gripper operates
  in the shared tabletop environment used for Key Press, Drawer Open, and
  Peg Insert.
  Three Intel RealSense D435i cameras provide complementary views:
  the orange-marked wrist-mounted view (top right),
  the blue-marked elevated external oblique view (middle right),
  and the red-marked lower external frontal-oblique view (bottom right).
  The colored markers in the overview identify the camera locations and match
  the corresponding views.}
  \label{fig:supp-hardware-setup}
\end{figure}

The study uses a Franka Research 3 arm equipped with a Robotiq 2F-85
parallel-jaw gripper across Key Press,
Drawer Open,
and Peg Insert so that hardware variation is not confounded with reward pressure.
Figure~\ref{fig:supp-hardware-setup} shows the physical platform,
shared task environment,
and three-camera layout.

Throughout this supplement,
we use learned progress (LP) for the frozen learned reward
and privileged diagnostics (PD) for the non-deployable diagnostic reward family.
In the reported experiments,
PD is instantiated with AprilTag-based privileged geometry.
The policy commands Cartesian pose increments at 12\,Hz,
which are executed by a Cartesian impedance controller.
We use a ConRFT-style consistency-policy actor--critic initialized from
demonstrations~\citep{Nakamoto2023CalQL,Chen2025ConRFT}.
Offline initialization trains a Cal-QL critic and a consistency
behavior-cloning actor;
online fine-tuning uses an ensemble temporal-difference (TD) critic together with role-separated
behavior cloning for demonstrations and corrective interventions.
Both offline initialization and fixed-data training use the task-specific
buffer of 40 successful demonstration trajectories.
The Q-learning and behavior-cloning terms have weights $1.0$ and $0.3$,
respectively.
Across tasks, the learner uses Adam with a batch size of 128 and learning
rates of $3\times10^{-4}$ for both the actor and critic.
We use a discount factor of $0.99$ and a $2{:}1$ critic-to-actor update ratio.
Fixed-data policies receive 20,000 gradient updates.
The actor uses a frozen Octo-small feature backbone~\citep{Octo2024},
and the double-Q critic uses frozen ImageNet-pretrained ResNet-10 visual
encoders.
The policy receives side and wrist red--green--blue (RGB) observations together with
proprioception.
Within each task,
all pressure cells share the learner family,
observation and action interface,
initialization distribution,
collection and replay policy,
robot controller,
reset and intervention protocol,
evaluation cadence,
and interaction budget.
Task-specific action scales,
horizons,
and Cartesian impedance parameters are listed in
Table~\ref{tab:supp-robot-control}.
They remain fixed across pressures within each task but may differ across tasks.
Visited states and replay contents are allowed to change endogenously with the returned policy.

\begin{table*}[t]
  \centering
  \small
  \setlength{\tabcolsep}{4pt}
  \begin{tabular*}{\linewidth}{@{\extracolsep{\fill}}llccc@{}}
    \toprule
    \textbf{Setting} & \multicolumn{4}{l@{}}{\textbf{Shared configuration}} \\
    \midrule
    Robot and end effector
      & \multicolumn{4}{l@{}}{Franka Research 3; Robotiq 2F-85} \\
    Visual sensors
      & \multicolumn{4}{l@{}}{One wrist-mounted and two external Intel RealSense D435i RGB-D cameras; $640\!\times\!480$} \\
    Policy images
      & \multicolumn{4}{l@{}}{Two-frame RGB stack; side $256\!\times\!256$, wrist $128\!\times\!128$} \\
    Proprioception
      & \multicolumn{4}{l@{}}{TCP pose and velocity, TCP force and torque, and gripper position} \\
    High-level interface
      & \multicolumn{4}{l@{}}{Normalized Cartesian pose increments at 12\,Hz; ROS Cartesian impedance control} \\
    \midrule
    \textbf{Setting} & \textbf{Units} & \textbf{Key Press} & \textbf{Drawer Open} & \textbf{Peg Insert} \\
    \midrule
    Gripper & -- & Gripper closed & Policy controls gripper & Gripper closed \\
    Action scale
      & Translation (m), rotation (rad), gripper
      & $(0.02,0.01,1.0)$
      & $(0.10,0.05,1.0)$
      & $(0.02,0.05,1.0)$ \\
    Episode horizon
      & Policy steps
      & 200 & 300 & 300 \\
    Compliance gains
      & $(K_t,D_t,K_r,D_r)$
      & $(1800,89,150,7)$
      & $(1800,89,150,7)$
      & $(2000,89,120,7)$ \\
    \bottomrule
  \end{tabular*}
  \caption{Physical platform, observations, and task-specific control settings.
  $K_t$ and $D_t$ denote translational stiffness and damping;
  $K_r$ and $D_r$ denote rotational stiffness and damping.
  Gains are reported in the implementation's native configuration units;
  no additional unit conversion is applied.
  Task-specific values are fixed across reward conditions within each task.}
  \label{tab:supp-robot-control}
\end{table*}

Physical completion follows the task-specific rules above and does not reuse
either an LP or PD score.
Key Press and Drawer Open are labeled by the registered system event and the
calibrated side-camera AprilTag threshold,
respectively;
Peg Insert is labeled by the operator under the predeclared insertion
criterion.
No-intervention evaluation disables SpaceMouse action takeover but retains this
completion labeling.
During online training,
the operator initiates SpaceMouse takeover when,
based on the observed robot motion and task state,
the policy is judged to be progressing toward failure.
The operator applies corrective actions until the robot returns to a
recoverable,
task-aligned state and then relinquishes control,
after which the policy continues the same episode.
Corrective transitions are retained in the learning buffers and used by the
role-separated update.
After every episode,
the robot and task objects are returned to a valid task-specific starting
state.
The completion channel provides unit terminal reward,
and no task uses an intermediate stage reward.

\newpage
The common pressure grid is
$\{0,0.1,0.3,0.5,1,3,5,10\}$.
The zero-pressure condition uses the unit terminal reward without LP or PD
shaping;
positive cells use the same frozen learned progress model within each task.
Task-specific reference budgets are $7{,}500$ robot steps for Key Press,
$24{,}000$ for Drawer Open,
and $30{,}000$ for Peg Insert.
Every final independent evaluation contains 40 no-intervention episodes per run.
Checkpoints are saved every 500 learner updates,
corresponding to 1,500 robot interaction steps.
Stable reference success requires two consecutive evaluation checkpoints at the frozen terminal-only (T-only) reference success of 1.0.

\subsection{Run Design}

The primary LP-versus-terminal-only online grid contains three tasks,
eight pressures,
and three independent runs per cell,
for 72 online training runs.
The fixed-data sweep uses the same grid and three training repeats per cell under shared data support.
Each fixed-data policy is trained with Cal-QL for 20,000 gradient updates on
the same task-specific buffer of 40 successful demonstration trajectories.
The AprilTag-based PD instantiation is evaluated at one selected pressure per task with three runs per diagnostic cell,
for 9 PD runs and 81 online reinforcement-learning training runs on the physical robot platform in the primary LP, terminal-only, and PD analysis.

Before inspecting any PD outcomes,
we preselect one task-specific diagnostic stress pressure at which the LP sweep
shows pronounced failure.
This diagnostic choice selects $\lambda=5$ for Key Press,
$\lambda=3$ for Drawer Open,
and $\lambda=1$ for Peg Insert.
The selected cells are frozen after the LP sweep and are diagnostic probes,
not first-failure thresholds or deployment recommendations.

Table~\ref{tab:protocol-matrix} summarizes how the four evidence sources
support the main-paper diagnostic hierarchy.

\begin{table*}[t]
  \centering
  \small
  \renewcommand{\arraystretch}{1.21}
  \setlength{\tabcolsep}{4pt}
  \begin{tabular*}{\linewidth}{@{\extracolsep{\fill}}ll
                      >{\raggedright\arraybackslash}p{0.34\linewidth}
                      >{\raggedright\arraybackslash}p{0.272\linewidth}@{}}
    \toprule
    \textbf{Evidence} & \textbf{Role} & \textbf{Controls and scale} & \textbf{Reported output} \\
    \midrule
    Static audit
      & Proxy-risk warning
      & Frozen LP; 40 success, 40 failure, and 40 near-miss trajectories per task
      & Success--failure AUROC; near-miss high-LP rate \\
    \addlinespace[3pt]
    Fixed-data offline RL
      & Candidate screening
      & Shared data, learner, updates, and evaluation; $3\times8\times3$ runs
      & Offline success; cutoff; retained set \\
    \addlinespace[3pt]
    Online LP sweep
      & Closed-loop response
      & Shared initialization, learner, controller, and budget; $3\times8\times3$ runs
      & Success; HPF; intervention; learning time \\
    \addlinespace[3pt]
    LP--PD contrast
      & Failure localization
      & Matched seed, initialization, pressure, budget, and evaluation; $3\times3$ paired runs
      & Absolute outcomes; paired direction-aligned changes \\
    \bottomrule
  \end{tabular*}
\caption{Protocol matrix separating the four evidence roles.
Static evidence is descriptive,
fixed-data evidence screens candidates,
and online evidence determines the empirical acceptable pressure set.}
  \label{tab:protocol-matrix}
\end{table*}

\subsection{Independent Completion,
Terminal-Correct Potential-Based Reward Shaping (PBRS),
and a Qualitative Local Interpretation}

For task $\tau$,
let $s_t$ and $a_t$ denote the state and action at transition $t$,
and let $h_{0:t+1}=(s_0,a_0,\ldots,a_t,s_{t+1})$ denote the interaction
history through the successor state.
The fixed completion predicate $C_\tau$ maps this history to the binary
completion label $c_t$,
and the terminal reward $r_t^T$ is
\begin{equation}
  c_t=C_\tau(h_{0:t+1})\in\{0,1\},
  \qquad
  r_t^T=c_t.
  \label{eq:supp-independent-completion}
\end{equation}
The predeclared criterion $C_\tau$ remains fixed across reward conditions and does not reuse either LP or PD.
Its independence is semantic:
the terminal anchor encodes task completion rather than either notion of apparent progress.

Let $\Phi$ denote the frozen LP or PD potential used in the reward condition,
$\gamma\in(0,1)$ the discount factor,
and \mbox{$\lambda\geq0$} the reward-pressure coefficient.
For an episode with $H$ transitions,
$t=0,\ldots,H-1$,
define
\begin{equation}
\begin{aligned}
  m_t&=1-\mathbf{1}[\mathrm{done}_t],\\
  F_t&=\gamma m_t\Phi(s_{t+1})-\Phi(s_t),\\
  r_t^\lambda&=r_t^T+\lambda F_t.
\end{aligned}
  \label{eq:supp-terminal-correct-pbrs}
\end{equation}
Here $\mathrm{done}_t$ is the episode-ending indicator,
$m_t$ is its continuation mask,
$F_t$ is the potential-based shaping increment,
and $r_t^\lambda$ is the resulting pressure-weighted reward.
Every episode-ending transition is marked done,
so $m_{H-1}=0$ and the successor potential is explicitly zeroed.
The shaping return telescopes as
\begin{align}
  \sum_{t=0}^{H-1}\gamma^tF_t
  &=\sum_{t=0}^{H-1}\gamma^{t+1}m_t\Phi(s_{t+1})
    -\sum_{t=0}^{H-1}\gamma^t\Phi(s_t) \notag\\
  &=\sum_{t=1}^{H-1}\gamma^t\Phi(s_t)
    -\left[\Phi(s_0)+\sum_{t=1}^{H-1}\gamma^t\Phi(s_t)\right] \notag\\
  &=-\Phi(s_0).
  \label{eq:supp-pbrs-telescoping}
\end{align}
Let $G_H^\lambda=\sum_{t=0}^{H-1}\gamma^t r_t^\lambda$ and
$G_H^T=\sum_{t=0}^{H-1}\gamma^t r_t^T$.
Hence $G_H^\lambda=G_H^T-\lambda\Phi(s_0)$.
Under the standard PBRS assumptions~\citep{Ng1999,Grzes2017},
a common initial-state distribution makes this a policy-independent offset,
so changing $\lambda$ does not change task-optimal policy ordering.
This terminal-correct result is the ideal null model used in the paper.

For a nonterminal prefix ending at $h<H-1$,
the same expansion instead gives
\begin{equation}
  \sum_{t=0}^{h}\gamma^tF_t
  =-\Phi(s_0)+\gamma^{h+1}\Phi(s_{h+1}).
  \label{eq:supp-prefix-telescoping}
\end{equation}
The endpoint term provides intuition for why incomplete high-potential states
can receive substantial finite-prefix shaping signal.
It does not by itself prove a biased TD fixed point.
Indeed,
if an exact value-function transformation
$Q^\lambda(s,a)=Q^T(s,a)-\lambda\Phi(s)$ is maintained,
the corresponding potential terms cancel in the one-step TD error.
Here $Q^T$ and $Q^\lambda$ denote the terminal-only and shaped action-value
functions,
respectively,
for state--action pair $(s,a)$.
The paper therefore uses Eq.~\ref{eq:supp-prefix-telescoping} only as
finite-prefix intuition and treats pressure sensitivity as a property of the
implemented finite learner.

The returned policy can nevertheless vary with pressure under finite physical-robot data and updates.
Writing the implemented update and data collection schematically as
\[
  \theta_{k+1}^\lambda
  =\mathcal U(\theta_k^\lambda,\mathcal D_k^\lambda;r^\lambda),
  \qquad
  \Delta\mathcal D_{k+1}^\lambda
  \sim d^{\pi_{\theta_{k+1}^\lambda}},
\]
shows the two coupled dependencies.
Here $k$ indexes learner updates,
$\theta_k^\lambda$ denotes the learner parameters,
$\mathcal U$ is the implemented update operator,
$\pi_\theta$ is the policy induced by parameters $\theta$,
and $d^\pi$ denotes the policy-induced state--action visitation distribution.
Further,
$\mathcal D_k^\lambda$ is the replay buffer and
$\Delta\mathcal D_{k+1}^\lambda$ is the newly collected policy-induced data.
Changing $\lambda$ rescales LP-derived targets within the update
and changes the data entering future replay through the resulting policy.
Function approximation,
target estimation,
behavior-cloning regularization,
finite updates,
and policy-induced data can therefore produce different finite-budget returned
policies even though the complete shaping return telescopes to an initial-state
constant.

For the qualitative local first-order interpretation in the main paper,
fix a learner state and replay distribution and consider terminal-reward-aligned
local behavior $\pi_T$ and LP-aligned local behavior $\pi_{\mathrm{LP}}$.
Let $\Delta_T>0$ summarize the local first-order update preference supplied by
sampled terminal-reward evidence for $\pi_T$ over $\pi_{\mathrm{LP}}$,
and let $\Delta_{\mathrm{LP}}>0$ summarize the opposing preference supplied by a
unit of sampled LP evidence.
Under the local additive decomposition,
define the signed local preference margin $M_\lambda$ by
\begin{equation}
  \begin{gathered}
  M_\lambda=\lambda\Delta_{\mathrm{LP}}-\Delta_T,\\
  M_\lambda>0
  \Longleftrightarrow
  \lambda>\lambda_{\mathrm{bal}}:=\frac{\Delta_T}{\Delta_{\mathrm{LP}}}.
  \end{gathered}
  \label{eq:supp-finite-budget-margin}
\end{equation}
Conditional on this model,
$M_\lambda>0$ is a local reversal in the relative update preference.
The quantity $\lambda_{\mathrm{bal}}$ is the corresponding local balancing
pressure.
Both terms depend on the current learner,
sample coverage,
LP error,
replay composition,
and update budget.
The comparison illustrates one possible finite-learning mechanism,
whereas the online sweep establishes whether and where a directional shift is
observed in the implemented system.

\subsection{LP and AprilTag-Based PD Instantiation}

LP is produced by an 8B-parameter general reward model (GRM).
For each task,
we fully fine-tune all GRM parameters on 100 successful task trajectories and
freeze the resulting task-specific checkpoint before reward assessment,
offline relabeling,
or online policy training.
Fine-tuning uses AdamW for 5,000 optimizer steps,
with peak learning rates of $1\times10^{-5}$ for the language-model and
multimodal-projector parameters and $5\times10^{-7}$ for the vision tower,
a 3\% warm-up followed by cosine decay,
and a weight decay of $0.01$.
We use a per-device batch size of 1 and four gradient-accumulation steps
across eight GPUs,
yielding an effective batch size of 32.
For Drawer Open,
gripper events partition the trajectories into stage-conditioned subsets for
fine-tuning and scoring.
Its deployable input combines the frozen task context with wrist and external
RGB observations and a structured state prompt containing the tool-center-point (TCP) pose,
gripper state,
TCP velocity,
force,
and torque.
The checkpoint,
score orientation,
prompt format,
camera mapping,
and calibration-based normalization are frozen before any pressure sweep;
the resulting potential is clipped to $[0,1]$.
The same frozen model and normalization are used at every LP pressure within a task.

\newpage
After each episode,
trajectory frames are batch-scored at a fixed stride.
Following Multi-Perspective Progress Fusion~\citep{Tan2025RoboDopamine},
we compute incremental,
forward-anchored,
and backward-anchored progress estimates and use their arithmetic mean as the
sampled LP potential;
intermediate potentials are temporally interpolated.
The resulting per-transition potentials are converted to shaped rewards before
the transitions are inserted into replay.
The frame stride,
comparison aggregation,
interpolation rule,
score direction,
normalization statistics,
prompt template,
camera mapping,
and selected checkpoint hash are recorded as part of the task-specific reward
configuration.

In the reported experiments,
the PD signal uses only AprilTag-based privileged geometry.
The wrist red--green--blue plus depth (RGB-D) detector returns the tag pose,
and the tag and goal poses are expressed in a common calibrated coordinate frame.
For task $\tau$,
let $p_{\mathrm{tag}}(t)$ be the detected tag-center position and
$p_{\mathrm{goal},\tau}$ the calibrated target position at the required
completion geometry.
Their Euclidean distance and the PD potential are
\begin{equation}
\begin{aligned}
  d_t&=\left\|p_{\mathrm{tag}}(t)-p_{\mathrm{goal},\tau}\right\|_2,\\
  \Phi^{\mathrm{PD}}(s_t)
  &=1-\operatorname{clip}\!\left(\frac{d_t}{d_0+\epsilon},0,1\right).
\end{aligned}
  \label{eq:supp-apriltag-potential}
\end{equation}
Here $d_0$ denotes $d_t$ at the first frame of the episode,
$\epsilon>0$ is a numerical stabilizer,
and $\operatorname{clip}(x,0,1)$ truncates $x$ to $[0,1]$.
The target represents the depressed-key pose for Key Press,
the required opening displacement for Drawer Open,
and the socket or insertion target for Peg Insert.

All tags use the \texttt{tag25h9} family;
Key Press,
Drawer Open,
and Peg Insert use tag identifiers 6,
0,
and 5 with physical widths 40,
45,
and 50\,mm,
respectively.
Camera intrinsics,
wrist-camera extrinsics,
coordinate-frame convention,
and target geometry are frozen before the diagnostic runs.

Each run records detection confidence,
tag visibility,
and the calibration identifier.
Low-confidence,
occluded,
or missing detections are marked unavailable and are not converted directly into apparent progress.
The implementation carries forward the last valid PD potential within the episode,
using the reset potential before the first valid detection,
and applies the same done-masked potential difference as in Eq.~\ref{eq:supp-terminal-correct-pbrs}.
Equivalently,
the carried value is part of an augmented state $\tilde s_t=(s_t,\bar\Phi_t^{\mathrm{PD}})$,
where $\bar\Phi_t^{\mathrm{PD}}$ denotes the last valid (or reset) PD potential,
so the availability-conditioned potential is defined at every transition.
Every done transition zeros the successor-potential term.
AprilTag geometry is instrumented and diagnostic:
it is not a deployable learned reward.

\twocolumn[{\section{Metrics, Thresholds, and Statistical Sensitivity}\vspace{5pt}}]

\subsection{Online Outcomes and High-LP Physical Failure (HPF) Auditing}

Let $B_T$ denote the task-specific reference interaction budget.
Final independent success is the fraction of 40 no-intervention evaluation episodes at $B_T$ that satisfy the fixed physical-completion criterion.
The online HPF rate pools failed episodes from online training over $[0,B_T]$
and all independent checkpoint evaluations.
For task $\tau$ and dense source $D\in\{\mathrm{LP},\mathrm{PD}\}$,
let $\Phi_\tau^D$ be the frozen source-specific potential,
$q_\tau^D$ its success-calibrated high-progress threshold,
and $W_\tau(e)$ the predeclared failure-relevant window of episode $e$.
For reward condition $\kappa$ and run $j$,
let $\mathcal E_{\tau,\kappa,j}$ be the episode pool defined in the main paper,
and let $D_\kappa=\mathrm{LP}$ for T-only and LP conditions and
$D_\kappa=\mathrm{PD}$ for PD conditions.
The binary variable $c_\tau(e)$ records whether episode $e$ satisfies task
$\tau$'s completion predicate,
and $\mathbf{1}[\cdot]$ denotes an indicator.
The HPF indicator is
\begin{equation}
  \begin{aligned}
  H_{\tau,D_\kappa}(e)
  &=\mathbf{1}[c_\tau(e)=0]\\
  &\quad{}\cdot\mathbf{1}\!\left[
   \max_{t\in W_\tau(e)}\Phi_\tau^{D_\kappa}(s_t)\ge q_\tau^{D_\kappa}
   \right].
  \end{aligned}
  \label{eq:supp-hpf-indicator}
\end{equation}
The run-level conditional rate is
\begin{equation}
  \operatorname{HPFRate}_{\tau,\kappa,j}
  =
  \frac{\sum_{e\in\mathcal E_{\tau,\kappa,j}}H_{\tau,D_\kappa}(e)}
       {\sum_{e\in\mathcal E_{\tau,\kappa,j}}\mathbf{1}[c_\tau(e)=0]}.
  \label{eq:supp-hpf-rate}
\end{equation}
If the denominator is zero,
the online HPF rate is not applicable (N/A) rather than zero.
The source-specific potential,
threshold convention,
failure-window rule,
and episode-level aggregation are frozen before the sweep and applied unchanged
within each reward source.

Intervention rate is cumulative intervention steps divided by robot interaction steps over $[0,B_T]$.
Intervention-event counts and active human minutes are supplementary cost decompositions and do not replace the rate used in the acceptance criterion.
Time to stable reference success is the first interaction step at which two consecutive checkpoints reach the frozen T-only reference success of 1.0,
normalized by $B_T$.
A run that does not satisfy this condition within $B_T$ is right-censored and is not imputed as reaching at $B_T$.

\subsection{Empirical Acceptable-Pressure Rule}

For each online metric,
we average the three run-level values.
A cell is \textsc{accepted} when mean final success is at least $0.95$
and the mean online HPF and intervention rates are both at most $0.50$;
otherwise it is \textsc{outside}.
Time to reference is excluded from this classification.

\begin{table}[!t]
  \centering
  \small
  \setlength{\tabcolsep}{2pt}
  \begin{tabular*}{\linewidth}{@{\extracolsep{\fill}}lrll@{}}
    \toprule
    \textbf{Task} & $\boldsymbol{B_T}$ & \textbf{Accepted} ($\lambda>0$) & \textbf{Outside} \\
    \midrule
    Key Press & 7,500 & $0.1,0.3,0.5,1,3$ & $5,10$ \\
    Drawer Open & 24,000 & $0.1,0.3,0.5$ & $1,3,5,10$ \\
    Peg Insert & 30,000 & $0.1,0.3$ & $0.5,1,3,5,10$ \\
    \bottomrule
  \end{tabular*}
  \caption{Task-specific reference budgets and empirical classes.
  The T-only control ($\lambda=0$) is accepted for all three tasks and is omitted from the nonzero sets.}
  \label{tab:supp-regimes}
\end{table}

Key Press remains \textsc{accepted} at $\lambda=3$,
with mean success $0.975$ and mean HPF rate $0.438$.
Drawer Open at $\lambda=1$ and Peg Insert at $\lambda=0.5$ are
\textsc{outside} because their mean success values,
$0.883$ and $0.933$,
fall below $0.95$.

The stable-reference time panel draws a connected summary only when at least two of three runs reach the target.
Its center is the median of reached runs,
its band spans their minimum and maximum,
and censored runs are marked separately.

\subsection{Static Diagnostic Computation}

\begin{figure}[t]
  \centering
  \includegraphics[width=\linewidth]{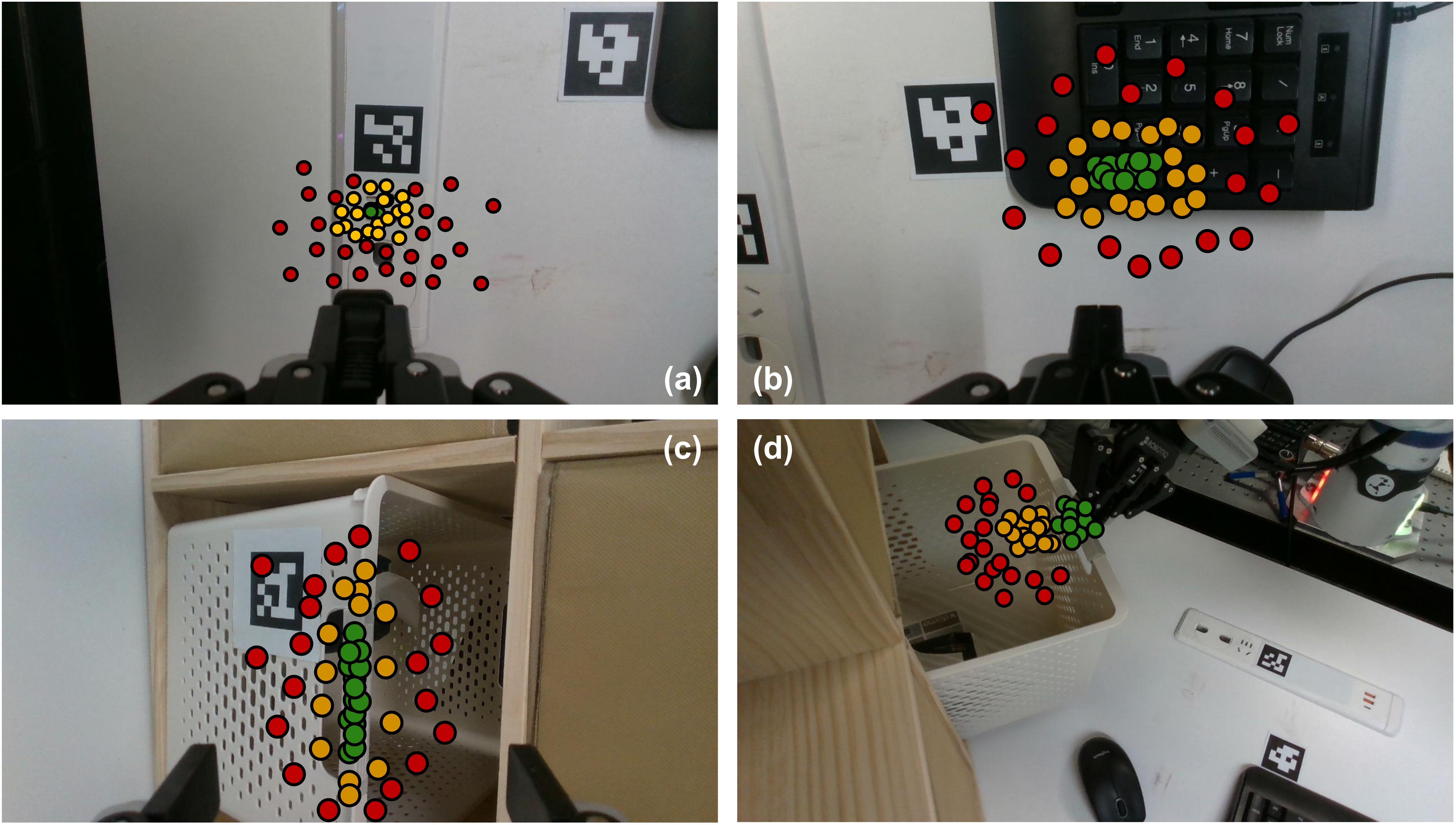}
  \caption{Static-audit sampling regions.
  Red, amber, and green markers denote sampled failure, near-miss, and
  successful-completion locations, respectively.
  Panels show (a) Peg Insert, (b) Key Press, and (c)--(d) two views of
  Drawer Open.
  The markers visualize data collection only; trajectory labels follow the
  independent physical-completion criteria and do not use image-plane
  position or LP score.}
  \label{fig:supp-static-sampling-regions}
\end{figure}

Let
$S_L(e)=\max_t\Phi_\tau^{\mathrm{LP}}(s_t)$
be the frozen episode-level LP score,
computed over the complete trajectory before PBRS differencing.
The area under the receiver operating characteristic curve (AUROC) for
success--failure LP ranking is computed over successful episodes $e^+$ and
failed episodes $e^-$:
\begin{equation}
\begin{aligned}
  \operatorname{AUROC}
  &=\Pr[S_L(e^+)>S_L(e^-)]\\
  &\quad+\tfrac12\Pr[S_L(e^+)=S_L(e^-)] .
\end{aligned}
  \label{eq:supp-static-auroc}
\end{equation}
The frozen static audit pool separates successful episodes,
clean failures,
and completion-adjacent near misses for each task.
The reported pool contains 40 successful,
40 failed,
and 40 near-miss episodes per task.
One episode contributes one score;
outcome labels are assigned by the fixed physical-completion criterion rather than LP,
PD,
or image-plane distance.
Figure~\ref{fig:supp-static-sampling-regions} visualizes the spatial sampling
regions used to collect the three outcome strata.
Representative near misses include unregistered or non-target key actuation,
failed grasp or early drawer release,
and wrong-angle or jammed peg insertion.
The near-miss trajectories were deliberately generated by a human operator as
completion-boundary stress cases rather than sampled from policy-training
failures.
For each task,
the operator brought the robot close to apparent completion while
intentionally violating at least one completion-critical condition.
Physical outcome labels were assigned before inspecting LP scores.
These trajectories were used only for static auditing and were not added to
policy-training replay.

For static diagnostics,
the success-calibrated high-LP threshold is the 5th percentile of $S_L(e)$ on
the successful calibration trajectories for the same task.
The near-miss high-LP rate is the fraction of hard-negative episodes whose
static LP score falls inside this success-calibrated high-LP region.
Near misses are not used in the AUROC calculation.
The main paper uses AUROC and near-miss high-LP rate only as descriptive
proxy-risk warnings.
They do not enter the fixed-data candidate rule and do not replace closed-loop evidence.

\subsection{Offline Screening}

\begin{table*}[!t]
  \centering
  \small
  \setlength{\tabcolsep}{3pt}
  \begin{tabular*}{\linewidth}{@{\extracolsep{\fill}}lccccccc@{}}
    \toprule
    & \multicolumn{4}{c}{\textbf{Offline screening decision}}
    & \multicolumn{3}{c}{\textbf{Retrospective online check}} \\
    \cmidrule(lr){2-5}\cmidrule(l){6-8}
    \textbf{Task} & $s^0$ & Best $(\lambda,s)$ & Cut. & Retained $\lambda$ & Prune & Recall & Ret.\ risk \\
    \midrule
    Key Press   & .417 & $(5,.633)$  & 5  & $.1,.3,.5,1,3,5$ & 14.3\% & 100\% & 16.7\% \\
    Drawer Open & .117 & $(1,.267)$  & 1  & $.1,.3,.5,1$     & 42.9\% & 100\% & 25.0\% \\
    Peg Insert  & .033 & $(.5,.092)$ & .5 & $.1,.3,.5$       & 57.1\% & 100\% & 33.3\% \\
    \midrule
    \textbf{Pooled} & -- & -- & -- & 13/21 & 38.1\% & 100\% (10/10) & 23.1\% (3/13) \\
    \bottomrule
  \end{tabular*}
  \caption{Fixed-data screening under the maximum-success cutoff rule.
  Here $s^0=\bar s_\tau^{\mathrm{off}}(0)$ is the T-only offline success;
  Best $(\lambda,s)$ gives the largest pressure attaining the maximum mean
  offline success and that success value;
  Cut.\ is the resulting pressure cutoff.
  For each task,
  the largest pressure attaining maximum mean offline success defines the
  cutoff,
  and all lower tested pressures are retained.
  Prune is the fraction of nonzero pressures removed;
  Recall is the fraction of online-accepted pressures retained;
  Ret.\ risk is the fraction of retained pressures later labeled outside.
  Online labels enter only these retrospective quantities.}
  \label{tab:supp-screening}
\end{table*}

Let $\Lambda_\tau$ denote the tested pressure grid and
$\bar s_\tau^{\mathrm{off}}(\lambda)$ the mean no-intervention success
across the 3 fixed-data runs.
We define the cutoff as
\begin{equation}
  \lambda_\tau^\star
  =
  \max\!\left(
    \arg\max_{\lambda\in\Lambda_\tau}
    \bar s_\tau^{\mathrm{off}}(\lambda)
  \right).
  \label{eq:supp-screening-cutoff}
\end{equation}
Let $\Lambda_{\tau,+}$ denote the tested nonzero pressures.
The downward-closed candidate envelope is
\begin{equation}
  \mathcal C_\tau
  =
  \left\{
    \lambda\in\Lambda_{\tau,+}:
    \lambda\leq\lambda_\tau^\star
  \right\}.
  \label{eq:supp-candidate-envelope}
\end{equation}
When multiple pressures attain the same maximum mean success,
the largest maximizer defines the cutoff.
A pressure with a missing offline evaluation is ineligible to define the
cutoff.
The $\lambda=0$ control is retained separately and excluded from pruning and
acceptable-pressure-recall denominators.
Static metrics do not enter the candidate rule.

\subsection{Operating-Rule Sensitivity}

To test whether the empirical pressure boundaries are artifacts of the
predeclared operating thresholds,
we vary one threshold at a time while holding the other two at their primary
values:
minimum success $0.95$,
maximum online HPF rate $0.50$,
and maximum intervention rate $0.50$.
Table~\ref{tab:supp-operating-sensitivity} reports the largest tested pressure
passing each perturbed rule.

\begin{table}[!t]
  \centering
  \small
  \setlength{\tabcolsep}{3pt}
  \begin{tabular*}{\linewidth}{@{\extracolsep{\fill}}llccc@{}}
    \toprule
    \textbf{Setting} & \textbf{Value(s)} & \textbf{Key} & \textbf{Drawer} & \textbf{Peg} \\
    \midrule
    Primary rule & $0.95 / 0.50 / 0.50$ & $3$ & $0.5$ & $0.3$ \\
    Min. success & $0.90,\ 0.925$ & $3$ & $0.5$ & $0.5$ \\
    Min. success & $0.975$ & $3$ & $0.5$ & $0.3$ \\
    Max. HPF rate & $0.40$ & $1$ & $0.5$ & $0.1$ \\
    Max. HPF rate & $0.60$ & $3$ & $0.5$ & $0.3$ \\
    Max. intervention & $0.40$--$0.60$ & $3$ & $0.5$ & $0.3$ \\
    \bottomrule
  \end{tabular*}
  \caption{Sensitivity of the maximum tested pressure passing the operating
  rule.
  Entries list the Key Press,
  Drawer Open,
  and Peg Insert boundaries when one criterion is varied and the other two
  retain their primary values.}
  \label{tab:supp-operating-sensitivity}
\end{table}

The exact boundary depends on the engineering tolerances,
but the conclusion that pressure limits are task dependent remains.
Tightening the HPF ceiling shifts all boundaries downward while preserving the
Key--Drawer--Peg ordering.
Lowering the success threshold to $0.90$ or $0.925$ makes the Drawer and Peg
boundaries coincide at $0.5$,
showing that their strict separation is not invariant to a more permissive
success requirement.
Varying the intervention ceiling from $0.40$ to $0.60$ does not change the
boundaries,
consistent with intervention serving as an auxiliary guardrail rather than the
primary decision criterion.

\subsection{Statistical Reporting}

The run is the statistical unit for every main-paper cell.
We report the mean $\pm$ one sample standard deviation (SD) across three runs,
and apply the fixed acceptance thresholds to the across-run means.
Right-censored time-to-reference runs are marked and are not substituted with $B_T$ in center statistics.
Conditional HPF rates with no failed episode are N/A.

LP--PD results report absolute group means and sample standard deviations in addition to paired,
direction-aligned mean differences.
Each run suffix denotes one of the three predeclared LP--PD pairs.
With $n=3$,
the manuscript does not interpret a non-significant contrast as equivalence and does not treat exploratory task comparisons as population-level causal effects.

\twocolumn[{\section{Complete Online and Diagnostic Results}\vspace{6pt}}]

\subsection{Complete Online Summary}

Table~\ref{tab:supp-online} reports the mean $\pm$ one sample standard deviation
across the three runs in each task--pressure cell.

\medskip
\noindent\begin{minipage}{\linewidth}
  \centering
  \setlength{\tabcolsep}{2pt}
  \renewcommand{\arraystretch}{1.29}
  \begin{tabular*}{\linewidth}{@{\extracolsep{\fill}}ccccc@{}}
    \toprule
    $\boldsymbol{\lambda}$ & \textbf{Class} & \textbf{Success} & \textbf{HPF} & \textbf{Int.} \\
    \midrule
    \multicolumn{5}{@{}l}{\textbf{Key Press}} \\
    0 & Op & $.992\pm.014$ & $.207\pm.021$ & $.249\pm.067$ \\
    .1 & Op & $1\pm0$ & $.284\pm.036$ & $.178\pm.014$ \\
    .3 & Op & $1\pm0$ & $.355\pm.027$ & $.185\pm.011$ \\
    .5 & Op & $1\pm0$ & $.345\pm.026$ & $.193\pm.009$ \\
    1 & Op & $1\pm0$ & $.382\pm.039$ & $.251\pm.025$ \\
    3 & Op & $.975\pm.025$ & $.438\pm.033$ & $.286\pm.023$ \\
    5 & Out & $.875\pm.043$ & $.593\pm.078$ & $.348\pm.019$ \\
    10 & Out & $.783\pm.095$ & $.653\pm.052$ & $.513\pm.056$ \\
    \midrule
    \multicolumn{5}{@{}l}{\textbf{Drawer Open}} \\
    0 & Op & $1\pm0$ & $.243\pm.062$ & $.215\pm.049$ \\
    .1 & Op & $1\pm0$ & $.160\pm.036$ & $.193\pm.065$ \\
    .3 & Op & $1\pm0$ & $.188\pm.060$ & $.158\pm.016$ \\
    .5 & Op & $1\pm0$ & $.294\pm.073$ & $.145\pm.026$ \\
    1 & Out & $.883\pm.052$ & $.342\pm.029$ & $.291\pm.040$ \\
    3 & Out & $.208\pm.113$ & $.538\pm.076$ & $.477\pm.022$ \\
    5 & Out & $.033\pm.058$ & $.592\pm.118$ & $.539\pm.084$ \\
    10 & Out & $0\pm0$ & $.713\pm.018$ & $.601\pm.071$ \\
    \midrule
    \multicolumn{5}{@{}l}{\textbf{Peg Insert}} \\
    0 & Op & $1\pm0$ & $.316\pm.026$ & $.202\pm.030$ \\
    .1 & Op & $1\pm0$ & $.364\pm.041$ & $.187\pm.020$ \\
    .3 & Op & $1\pm0$ & $.403\pm.018$ & $.186\pm.037$ \\
    .5 & Out & $.933\pm.058$ & $.421\pm.057$ & $.258\pm.037$ \\
    1 & Out & $.650\pm.100$ & $.457\pm.041$ & $.389\pm.073$ \\
    3 & Out & $.158\pm.063$ & $.461\pm.079$ & $.565\pm.044$ \\
    5 & Out & $.008\pm.014$ & $.649\pm.032$ & $.593\pm.018$ \\
    10 & Out & $0\pm0$ & $.664\pm.038$ & $.640\pm.029$ \\
    \bottomrule
  \end{tabular*}
  \captionof{table}{Complete online mean $\pm$ sample SD from three runs per
  task--pressure cell.
  Op and Out denote accepted and outside;
  Int. denotes intervention rate.}
  \label{tab:supp-online}
\end{minipage}

\medskip
For learning time,
each run is stored as reached or right-censored under the two-consecutive-checkpoint rule.
The main figure uses only reached values for its connected median and min--max band,
and displays every censored observation separately.
No censored step is treated as an attained reference time.

\newpage
\subsection{Controlled PD Results}

PD is evaluated only at $\lambda=5$,
$3$,
and $1$ for Key Press,
Drawer Open,
and Peg Insert.
These task-specific diagnostic stress cells were preselected before PD outcomes
were inspected because the LP sweep showed pronounced failure at those
pressures; they are not first-failure thresholds.
For success,
the direction-aligned mean change is PD$-$LP;
for the online HPF rate and intervention rate,
it is LP$-$PD.
Thus,
every positive effect denotes improvement under PD.
All direction-aligned changes are reported in percentage points (pp).

\medskip
\noindent\begin{minipage}{\linewidth}
  \centering
  \setlength{\tabcolsep}{2pt}
  \renewcommand{\arraystretch}{1.29}
  \begin{tabular*}{\linewidth}{@{\extracolsep{\fill}}lccc@{}}
    \toprule
    \textbf{Metric} & \textbf{LP} & \textbf{PD} & $\boldsymbol{\Delta}$ \textbf{(pp)} \\
    \midrule
    \multicolumn{4}{@{}l}{\textbf{Key Press} ($\lambda=5$)} \\
    Success & $.875\pm.043$ & $.992\pm.014$ & $11.7$ \\
    HPF rate & $.593\pm.078$ & $.136\pm.035$ & $45.7$ \\
    Intervention rate & $.348\pm.019$ & $.177\pm.054$ & $17.0$ \\
    \midrule
    \multicolumn{4}{@{}l}{\textbf{Drawer Open} ($\lambda=3$)} \\
    Success & $.208\pm.113$ & $.592\pm.038$ & $38.3$ \\
    HPF rate & $.538\pm.076$ & $.338\pm.058$ & $20.0$ \\
    Intervention rate & $.477\pm.022$ & $.375\pm.088$ & $10.2$ \\
    \midrule
    \multicolumn{4}{@{}l}{\textbf{Peg Insert} ($\lambda=1$)} \\
    Success & $.650\pm.100$ & $.892\pm.088$ & $24.2$ \\
    HPF rate & $.457\pm.041$ & $.283\pm.036$ & $17.4$ \\
    Intervention rate & $.389\pm.073$ & $.330\pm.040$ & $5.9$ \\
    \bottomrule
  \end{tabular*}
  \captionof{table}{Absolute LP and PD outcomes for the 9 PD runs and their matched LP runs.
  LP and PD entries are mean $\pm$ SD.
  Direction-aligned changes $\Delta$ are computed from three predeclared run pairs per task;
  each pair shares its learner seed and initialization checkpoint.}
  \label{tab:supp-pd}
\end{minipage}

\medskip
The matched LP--PD outcomes yield three task-specific recovery profiles.
Key Press shows broad recovery,
localizing the dominant failure source to LP progress-estimation error near the
discrete actuation boundary.
Drawer Open shows partial recovery,
indicating that LP conflates geometric advancement with staged completion.
Peg Insert shows metric-specific recovery:
PD corrects coarse positional and alignment errors,
while the remaining intervention burden localizes residual limitations to
contact-sensitive task geometry or low-level control.
Together,
these profiles localize the dominant plausible failure layer exposed at each
selected pressure within the controlled LP--PD contrast.

\end{document}